\documentclass[preprint,12pt]{elsarticle}

\usepackage{amsmath,amssymb}
\usepackage{graphicx}
\usepackage{booktabs}
\usepackage{multirow}
\usepackage{algorithm}
\usepackage{algpseudocode}
\usepackage{xcolor}
\usepackage{pgfgantt}
\usepackage{tikz}
\usetikzlibrary{patterns}
\usepackage{subcaption}
\usepackage{array}
\usepackage{url}
\usepackage{hyperref}
\usepackage{cleveref}
\usepackage{float}

\journal{Swarm and Evolutionary Computation}

\begin{document}

\begin{frontmatter}

\title{A Hybrid Discrete Differential Evolution Algorithm with
Tardiness-Guided Destroy-and-Repair Local Search for the Customer
Order Scheduling Problem with Missing Operations}

\author[inst1]{Gaurav Srivastava}
\ead{gauravs@iiita.ac.in}
\author[inst1]{Tanmesh Singh}
\ead{tanmeshsingh979@gmail.com}
\author[inst1]{Krishna Pratap Singh}
\ead{kpsingh@iiita.ac.in}
\author[inst2]{Sachchida Nand Chaurasia}
\ead{snchaurasia@bhu.ac.in}
\author[inst3]{Rammohan Mallipeddi\corref{cor1}}
\ead{mallipeddi.ram@gmail.com}
\cortext[cor1]{Corresponding author}

\address[inst1]{Department of Information Technology, Indian Institute of Information Technology Allahabad, Prayagraj 211015, India}

\address[inst2]{Department of Computer Science, Banaras Hindu University, Varanasi, Uttar Pradesh, 221005, India}

\address[inst3]{Department of Artificial Intelligence, School of Electronics Engineering, Kyungpook National University, Daegu, 37224, Republic of Korea}

\begin{abstract}
This paper addresses the customer order scheduling problem with missing operations, in which a customer order need not be processed on every machine and the objective is to minimize the total tardiness of the orders. The problem is $\mathcal{NP}$-hard and the size of its search space makes exact optimization impractical for the instances encountered in industrial practice. In this paper, we have proposed a hybrid discrete differential evolution algorithm for this problem. The mutation and crossover operators are designed by considering the permutation structure of the solution, and the inheritance ratio of the crossover is adjusted according to the difference in fitness between the two parents. The evolutionary search is hybridized with a destroy-and-repair local search in which orders are selected for removal by a weighting that combines the tardiness of an order with its position in the sequence, so that an order which finishes on time but delays the orders placed after it also becomes a candidate for relocation. All parameters of the proposed algorithm are calibrated using iterated racing. The proposed approach is tested on the 640 benchmark instances of de~Abreu et~al.~\cite{DEABREU2022101149}, which are the standard benchmark instances for this problem in the literature, and is compared with the ten methods reported for the same benchmark. The computational results show that the proposed algorithm obtains an average relative deviation index of 0.10 against 0.48 for the best of the existing methods, and returns the best known solution for 71.72\% of the instances against 21.88\% for the state-of-the-art approach. The improvement is statistically significant according to the Wilcoxon signed-rank test, and is obtained while consuming about one tenth of the computation time allowed to the competing methods.
\end{abstract}


\end{frontmatter}

\section{Introduction}

Efficient production scheduling is important for the better utilisation of resources, the reduction of operational costs and the on-time delivery of customer orders. As manufacturing systems evolve towards highly customised and flexible production environments, scheduling decisions become increasingly difficult, since a facility must deal simultaneously with a variety of customer requirements, different processing routes and stringent delivery commitments \cite{Pinedo2016,Baker1974,Allahverdi2015}.

In the customer order scheduling environment, a set of orders is processed on a set of dedicated parallel machines, where each machine performs one specific type of operation. An order is regarded as complete only when every operation it requires has been finished, so that its completion time is determined by the machine that finishes it last. This coupling across machines is what distinguishes customer order scheduling from a collection of independent single-machine problems and is the main source of its difficulty, because relocating one order alters the completion times of all the orders that follow it on every machine they share.

 A common property of many real manufacturing systems is that not every customer order has to be processed on every available machine. Some operations may be omitted entirely, depending on product specifications, quality requirements or customer preferences. This gives rise to the Customer Order Scheduling Problem with Missing Operations (COSPMO), denoted $DPm \rightarrow 0\,|\,missing\,|\,\Sigma T$ in the notation of Framinan et al.~\cite{Framinan2019}. A representative application reported in the literature arises in the pharmaceutical industry, and more precisely in laboratories for the quality control of raw materials, in-process products and finished goods, where each sample requires analysis on only those instruments relevant to it and each sample has a due date determined by its urgency~\cite{DEABREU2022101149}. The presence of missing operations makes the scheduling problem more complex, as the workloads of the machines become unbalanced, since each order occupies only the subset of machines that it requires.

Among the various performance measures considered in scheduling research, total tardiness is one of the most important, owing to its direct relation with delivery performance and customer satisfaction. Any delay in the delivery of an order can lead to contractual penalties, increased inventory costs and a loss of customer confidence. Achieving low tardiness is particularly difficult in environments with missing operations, where the completion time of an order depends on the interaction between machine eligibility, processing times and sequencing decisions.

The COSPMO is $\mathcal{NP}$-hard, since it reduces to the customer order scheduling problem with total tardiness minimisation, $DPm \rightarrow 0\,||\,\Sigma T_j$, when the number of missing operations is zero~\cite{DEABREU2022101149,Garey1979}. The number of candidate sequences grows factorially with the number of orders, so that exact methods such as mixed-integer linear programming (MILP) and constraint programming (CP) are able to solve only small instances within acceptable computation times. For the instance sizes encountered in industrial practice, heuristic and metaheuristic methods are therefore the practical alternative.

Research on customer order scheduling with a tardiness objective begins with the constructive rules of Lee~\cite{Lee2013} and the approximate algorithms of Framinan and Perez-Gonzalez~\cite{Framinan2018}, and has more recently been extended to settings with sequence-dependent setup times~\cite{de2021customer,de2022differential,antonioli2022minimizing}. The COSPMO itself was introduced by de~Abreu et~al.~\cite{DEABREU2022101149}, who proposed exact models, a size-reduction matheuristic and a Biased Random-Key Genetic Algorithm (BRKGA) that obtained the best results among the ten methods they evaluated and provides the current benchmark for this problem. These contributions are reviewed in detail in Section~\ref{sec:literature}.

In the case of the COSPMO, the existing approaches make limited use of the structure of the schedule: operators are applied either to random-key representations or to general-purpose permutation neighbourhoods, without taking into account which orders are tardy or, more importantly, which orders are responsible for the tardiness of others.

Motivated by these observations, this paper proposes a hybrid discrete differential evolution algorithm (\emph{HDDE}) for the COSPMO. The evolutionary approach employs a lightweight positional perturbation operator and an adaptive uniform order-based crossover, and is hybridised with a destroy-and-repair local search of the ruin-and-recreate type~\cite{Schrimpf2000}. The removal rule of this local search is designed around the structure of the problem, and all parameters of the algorithm are calibrated automatically using iterated racing~\cite{LopezIbanez2016}. 

The main contributions of this study are summarised as follows:

\begin{itemize}
\item We propose a tardiness-guided destroy-and-repair local search in which orders are selected for removal by a weight combining the tardiness of an order with a positional bias. The second component allows an order that finishes on time, but delays the orders placed after it, to also become a candidate for relocation.

\item We design an adaptive uniform order-based crossover whose inheritance ratio is determined by the difference in fitness between the two parents, so that recombination becomes progressively less disruptive as one parent comes to dominate the other. The adjustment introduces no additional parameter.

\item We show that the improvement is attributable to the proposed operators rather than to the use of differential evolution alone. The discrete differential evolution algorithm reported in the literature obtains an average relative deviation index of 20.92 on the benchmark instances, whereas the proposed discrete differential evolution approach obtains 0.10 on the same instances.

\item We obtain better solutions than the existing methods while using considerably less computation time. The proposed algorithm attains the lowest average relative deviation index in every instance group and returns the best known solution for 71.72\% of the instances, as against 21.88\% for the best existing method, while consuming on average only 10.7\% of the time limit allowed to the competing methods.
\end{itemize}

The remainder of this paper is organised as follows. Section~\ref{sec:literature} reviews the related literature. Section~\ref{sec:formulation} describes the problem and presents the mathematical model. Section~\ref{sec:methodology} details the proposed algorithm. Section~\ref{sec:experiments} reports the computational experiments and the statistical analysis. Finally, Section~\ref{sec:conclusion} presents the conclusions and directions for future research.

\section{Literature Review}
\label{sec:literature}

Customer order scheduling represents an important class of production scheduling problems in which a set of orders is processed on dedicated parallel machines and an order is regarded as complete only when all of its constituent operations have been finished. Unlike classical flow shop and job shop environments, the performance measure is therefore defined on the completion of orders rather than on individual operations. This couples the machine-level schedules through a common order sequence and distinguishes the problem from a set of independent single-machine scheduling problems.~\cite{Julien1990}. In this section we review the related literature, organised by performance measure, followed by the work on scheduling with missing operations and on the metaheuristic frameworks relevant to the approach proposed here.

The earliest studies in this environment considered completion-time objectives. Sung and Yoon~\cite{CHANGSUPSUNG1998247} addressed the minimisation of the total weighted completion time at a pre-assembly stage composed of two feeding machines and developed two constructive heuristics. Ahmadi et al.~\cite{Ahmadi2005} studied coordinated customer-order scheduling for quick response and proposed several heuristic solution procedures, while Leung et al.~\cite{Leung2007} further investigated the problem in a parallel dedicated-resource environment using priority rules and LP-based approximation algorithms. Wu et al.~\cite{wu2019using} later introduced a variant with ready times, for which dominance relations were embedded in a branch-and-bound algorithm and five constructive heuristics were used to initialise an iterated greedy procedure.

For the total completion time objective, Shi et al.~\cite{shi2015minimizing} developed a quadratic model that was transformed into an equivalent MILP formulation and solved by a nested partition algorithm. Framinan and Perez-Gonzalez~\cite{framinan2017new} proposed a constructive heuristic and a metaheuristic that outperformed the existing methods for this variant, and Riahi et al.~\cite{riahi2019tailoring} further refined that constructive heuristic and used it to initialise a metaheuristic combining perturbative and constructive procedures.

Other performance measures have also been examined. Kung et al.~\cite{kung2018metaheuristics} developed eight metaheuristics for a variant with unequal ready times and reported that simulated annealing based algorithms outperformed genetic algorithms. For the minimisation of the weighted number of tardy orders, Lin et al.~\cite{lin2019artificial} established dominance rules and a lower bound, and proposed a branch-and-bound algorithm together with a bee colony metaheuristic.

The total tardiness objective, which is the measure adopted in the present study, has received comparatively less attention. Lee~\cite{Lee2013} proposed four constructive algorithms, among which the order modified due date (OMDD) rule returned the best results. Framinan and Perez-Gonzalez~\cite{Framinan2018} subsequently proposed the FP algorithm, which outperforms OMDD, and introduced the JPF and JPO matheuristics, of which JPO proved superior. These methods have subsequently been used as important benchmarks for tardiness-oriented customer order scheduling and are included in the computational comparison reported in Section~\ref{sec:experiments}.

More recently, several studies have incorporated sequence-dependent setup times into this environment. Prata et al. studied this setting first for the makespan objective, for which two matheuristics were proposed~\cite{de2021customer}, and subsequently for the total completion time objective, for which a discrete differential evolution metaheuristic was developed and shown to outperform the existing solution procedures for that variant~\cite{de2022differential}. Antonioli et al.~\cite{antonioli2022minimizing} addressed total tardiness minimisation in the same setting by means of two constructive heuristics and a hybrid matheuristic based on the JPO algorithm.

Production environments in which some jobs bypass certain machines occur in a range of industrial settings, including the steel industry, electronics assembly, customised production and laboratory testing. The effect of missing operations has been studied for several shop configurations. Leisten and Kolbe~\cite{leisten1998note} and Rajendran and Ziegler~\cite{rajendran2001performance} investigated permutation flow shops with missing operations, Tseng et al.~\cite{tseng2008note} considered the two-stage hybrid flow shop, and Dios et al.~\cite{dios2018efficient} developed efficient heuristics for the hybrid flow shop. Missing operations have also been examined in cellular manufacturing systems~\cite{Wagneur1993}.

A common modelling simplification is to treat a missing operation as an operation with zero processing time. While convenient, this does not alter the fact that the workload becomes unevenly distributed across the machines, since each order occupies only the subset of machines that it requires. In the customer order scheduling environment this effect is particularly pronounced, because the completion time of an order is governed by the machine that finishes it last. The customer order scheduling problem with missing operations (COSPMO) was introduced by de Abreu et al.~\cite{DEABREU2022101149}, who developed a MILP formulation, a constraint programming model, a size-reduction matheuristic based on due-date partitioning, and a Biased Random-Key Genetic Algorithm (BRKGA) incorporating a 2-opt local search with swap neighbourhood and a parameter-free restart procedure. Their BRKGA obtained the best results among the ten methods evaluated on a testbed of 640 instances and constitutes the current state of the art for this problem.

Dispatching rules such as earliest due date and weighted shortest processing time offer very low computational cost, but their solution quality deteriorates when the problem involves tight due dates or strong interactions between machines~\cite{Baker1974,Lee2013}. Metaheuristics have therefore become the dominant solution approach for large-scale scheduling problems.

Genetic algorithms~\cite{Holland1975,Goldberg1989}, differential evolution~\cite{Storn1997}, particle swarm optimisation~\cite{Kennedy1995}, memetic algorithms~\cite{Moscato1989} and hybrid evolutionary frameworks~\cite{Talbi2009} have all been applied successfully to scheduling problems, owing to their ability to balance exploration and exploitation. The incorporation of local search into evolutionary algorithms has repeatedly been shown to improve solution quality by combining global search with problem-specific intensification. For job shop scheduling, Wang et al.~\cite{wang2025hybrid} combined genetic algorithms with tabu search and reported faster convergence and stronger final solutions, while Zhang et al.~\cite{ZHANG2024109917} applied a memetic framework to flexible scheduling problems in which local improvement steps substantially improved the underlying evolutionary search. Pan et al.~\cite{9937159} examined adaptive multi-population strategies for large-scale optimisation and argued that maintaining diversity across subpopulations is essential to avoiding premature convergence. Hoffmann et al.~\cite{Hoffmann2024} considered customer order scheduling on dedicated machines under an earliness-tardiness objective, again combining heuristic search with problem-specific refinements.

A related family of methods is based on the ruin-and-recreate principle~\cite{Schrimpf2000}, in which part of an incumbent solution is removed and subsequently reconstructed. This idea underlies iterated greedy algorithms~\cite{RUIZ20072033} and adaptive large neighbourhood search (ALNS)~\cite{Ropke2006}, the latter maintaining a portfolio of removal and insertion operators whose selection probabilities are updated online according to observed performance. Adaptive operator selection has since been widely adopted, although the conditions under which it outperforms a single well-chosen operator remain a subject of discussion in the literature.

It is worth distinguishing the proposed hybrid discrete differential evolution approach (\emph{HDDE}) from the discrete differential evolution (DE) algorithm of Prata et al.~\cite{de2022differential}, which is included among the benchmark methods of Section~\ref{sec:experiments} and which was adapted to the present variant by de~Abreu et~al.~\cite{DEABREU2022101149}. The two approaches differ in four respects. First, in the representation: their algorithm encodes a solution as $m$ separate permutations, one per machine, whereas the problem considered here requires a single permutation shared by all machines, which reduces the size of the search space from $(n!)^{m}$ to $n!$ and removes the need to maintain consistency between machine sequences. Second, in the differential operator: their mutant is formed in the permutation space by the difference-and-addition scheme $\omega \leftarrow \pi_{r_1} \oplus (\pi_{r_2} \ominus \pi_{r_3})$ applied position by position under a self-adjusted crossover rate, whereas the proposed algorithm employs a lightweight positional perturbation together with an order-based crossover whose inheritance ratio is determined by the fitness gap between the two parents and therefore requires no crossover rate to be set. Third, in the form of intensification: their algorithm applies two local searches, $L_1$ and $L_2$, that exploit heuristic dominance relations valid for the total completion time objective, and these are applied to the entire population at every generation, whereas the proposed algorithm applies a single destroy-and-repair local search to selected candidates only, under the invocation rule of Section~\ref{subsubsec:trigger}. Fourth, in the handling of stagnation: their algorithm restarts the entire population whenever its best and worst fitness values coincide, whereas the mechanism described in Section~\ref{subsec:selection} recycles individual slots that have ceased to contribute, leaving the remainder of the population intact. These differences reflect the change of objective as much as the change of framework, since the dominance relations underlying $L_1$ and $L_2$ are properties of total completion time and are not directly justified for the total-tardiness objective.

Based on the reviewed literature, the following research gaps can be emphasised:

\begin{itemize}
\item The total tardiness objective remains comparatively understudied in the customer order scheduling environment, and the COSPMO in particular has been addressed by only a single
study~\cite{DEABREU2022101149}.

\item The existing approaches to this problem rely on general-purpose evolutionary operators or on random-key representations, and therefore make limited use of problem-specific information. In particular, no existing operator distinguishes between orders that are themselves late and orders that are punctual but delay those placed after them, even though the latter are equally relevant when the objective is total tardiness.

\end{itemize}

To address these gaps, we develop a hybrid discrete differential evolution algorithm that incorporates a destroy-and-repair local search whose removal rule is designed to exploit precisely the schedule information that general-purpose operators ignore.

\section{Problem Formulation}
\label{sec:formulation}

This section formally describes the customer order scheduling problem with missing operations (COSPMO) addressed in this study. The problem setting, notation, and mathematical model follow the formulation introduced by de~Abreu et~al.~\cite{DEABREU2022101149}, which is adopted here to ensure that the results reported in Section~\ref{sec:experiments} are directly comparable with the existing literature.

\subsection{Problem Description}

The problem originates in the pharmaceutical industry, and more specifically in quality-control laboratories that analyse raw materials, in-process products, and finished goods. Each incoming sample (customer order) must undergo a set of analyses, and each analysis is performed on a dedicated piece of equipment (machine). Crucially, not every sample requires every type of analysis: a given order is processed only on the subset of machines relevant to it. Operations that are not required are referred to as \emph{missing operations}, and their presence is what distinguishes COSPMO from the classical customer order scheduling environment.

Formally, a set of $n$ customer orders must be processed on $m$ dedicated parallel machines. Each order $k$ has an associated due date $d_k$ and a processing time $p_{i,k}$ on each machine $i$ that it requires. A customer order is regarded as complete only when \emph{all} of its required operations have finished; consequently, the completion time of an order is governed by the machine that finishes it last. The objective is to determine a processing sequence that minimises the total tardiness of all orders.

The following assumptions, consistent with de~Abreu et~al.~\cite{DEABREU2022101149}, are adopted:

\begin{itemize}
  \item Each required analysis is processed on its corresponding dedicated machine.
  \item Each machine performs a given type of analysis and can process at most one order at a time.
  \item Processing times and setup times are deterministic and known in advance. Because setup times are order-dependent, they are absorbed into the processing times.
  \item Due dates are defined according to the urgency of each sample.
  \item An order need not be processed on all machines; that is, missing operations are permitted. Every order requires at least one operation, so that $\sum_{i=1}^{m} a_{i,k} \geq 1$ for all $k$.
  \item All orders are assumed to be available at the beginning of the scheduling horizon; no release dates or preemption are considered.
\end{itemize}

The parameter $\Theta$ controls how many operations are absent. Higher values of $\Theta$ correspond to sparser processing-time matrices, in which each order visits fewer machines. The benchmark instances used in Section~\ref{sec:experiments} consider $\Theta \in \{60\%, 80\%\}$, so that the corresponding processing-time matrices contain approximately $40\%$ and $20\%$ required operations, respectively.

\subsection{Notation}
Following the notation of Framinan et~al.~\cite{Framinan2019}, the problem is denoted $DPm \rightarrow 0\,|\,missing\,|\,\Sigma T$. \Cref{tab:notation} represents the notation used in problem formulation.

\begin{table}[t]
\centering
\caption{Notation used in the problem formulation.}
\label{tab:notation}
\begin{tabular}{lp{8.6cm}}
\toprule
Symbol & Description \\
\midrule
$n,\ m$         & Total number of orders and machines \\
$k,\ i$         & Indices for orders ($k \in \ 1,\dots,n\}$) and
                  machines ($i \in \{1,\dots,m\}$) \\
$j$             & Index for positions in the production sequence
                  ($j \in \{1,\dots,n\}$) \\
$p_{i,k}$       & Processing time of order $k$ on machine $i$ \\
$d_k$           & Due date of order $k$ \\
$a_{i,k}$       & Binary parameter: 1 if order $k$ requires machine $i$;
                  0 otherwise \\
$\Theta$        & Density of missing operations in the processing-time matrix; a value of $\Theta = 60\%$                           indicates that $60\%$ of the entries of $a_{i,k}$ are zero \\
                  
$\Pi$           & A permutation $\{\pi_1,\dots,\pi_n\}$ where $\pi_j$ denotes the order occupying position $j$ \\
$C_{i,\pi_j}$   & Completion time of order $\pi_j$ on machine $i$ \\
$C_{\pi_j}$     & Overall completion time of order $\pi_j$ \\
$T_{\pi_j}$     & Tardiness of order $\pi_j$ \\
$x_{k,j}$       & Binary decision variable: 1 if order $k$ is scheduled in position $j$; 0 otherwise \\
$T_j$           & Tardiness of the order occupying position $j$ \\
\bottomrule
\end{tabular}
\end{table}

\subsection{Completion Time and Tardiness Computation}
\label{subsec:completion}

A feasible solution is represented as a permutation $\Pi = \{\pi_1, \pi_2, \dots, \pi_n\}$ of the $n$ customer orders. As in the classical customer order scheduling environment, \emph{every machine processes the orders in the same sequence} $\Pi$; the machines differ only in \emph{which} orders they process, as determined by the missing operation matrix $a_{i,k}$.

The completion time of order $\pi_j$ on machine $i$ accumulates the processing times of all orders up to position $j$ that actually require machine $i$:

\begin{equation}
  C_{i,\pi_j} = \sum_{q=1}^{j} p_{i,\pi_q}\, a_{i,\pi_q},
  \qquad j = 1,\dots,n .
  \label{eq:machine_completion}
\end{equation}

Equivalently, in the recursive form used by the implementation, $C_{i,\pi_j} = C_{i,\pi_{j-1}} + p_{i,\pi_j}\, a_{i,\pi_j}$ with $C_{i,\pi_0} = 0$. Orders with $a_{i,\pi_j} = 0$ contribute nothing and are simply skipped on machine $i$.

Because an order is complete only once all of its required operations have finished, its overall completion time is the maximum over all machines:

\begin{equation}
  C_{\pi_j} = \max_{1 \leq i \leq m} \bigl\{ C_{i,\pi_j} \bigr\}.
  \label{eq:order_completion}
\end{equation}

The tardiness of order $\pi_j$ is then the non-negative lateness with respect to its due date:

\begin{equation}
  T_{\pi_j} = \max \bigl\{ C_{\pi_j} - d_{\pi_j},\ 0 \bigr\}.
  \label{eq:tardiness}
\end{equation}

The objective is to find the permutation $\Pi$ that minimises the total tardiness:

\begin{equation}
  \min\; Z(\Pi) = \sum_{j=1}^{n} T_{\pi_j}.
  \label{eq:objective}
\end{equation}

Equations~\eqref{eq:machine_completion}--\eqref{eq:objective} constitute the evaluation function used throughout Section~\ref{sec:methodology}: given any permutation, the total tardiness can be computed in $O(nm)$ time by a single left-to-right sweep of the sequence.

\subsection{Mixed-Integer Linear Programming Model}

For completeness, and to characterise the problem exactly, the mixed-integer linear programming (MILP) formulation of de~Abreu et~al.~\cite{DEABREU2022101149} is restated below. The model uses positional decision variables $x_{k,j}$ that assign order $k$ to position $j$ of the production sequence, together with continuous variables $T_j$ measuring the tardiness incurred at position $j$.

\begin{align}
  \text{minimise} \quad & \sum_{j=1}^{n} T_j
  \label{eq:milp_obj} \\[4pt]
  \text{subject to} \quad
  & \sum_{k=1}^{n} x_{k,j} = 1, & \forall j
  \label{eq:milp_c1} \\
  & \sum_{j=1}^{n} x_{k,j} = 1, & \forall k
  \label{eq:milp_c2} \\
  & T_j \;\geq\; \sum_{k=1}^{n}
      \Biggl( \sum_{r=1}^{j} p_{i,k}\,a_{i,k}\,x_{k,r}
              \;-\; d_k\,x_{k,j} \Biggr),
    & \forall i,\, j
  \label{eq:milp_c3} \\
  & T_j \;\geq\; 0, & \forall j
  \label{eq:milp_c4} \\
  & x_{k,j} \in \{0,1\}, & \forall k,\, j
  \label{eq:milp_c5}
\end{align}

Objective~\eqref{eq:milp_obj} minimises total tardiness. Constraints~\eqref{eq:milp_c1} ensure that exactly one order is assigned to each position, while constraints~\eqref{eq:milp_c2} guarantee that each order occupies exactly one position; together they enforce that the solution is a valid permutation. Constraints~\eqref{eq:milp_c3} link the positional assignment to the tardiness: for every machine $i$, the tardiness at position $j$ is at least the accumulated processing time on that machine up to position $j$ minus the due date of the order placed there. Because the constraint is imposed for every machine and $T_j$ is minimised, $T_j$ is driven to the maximum over machines, which is precisely Equations~\eqref{eq:order_completion}--\eqref{eq:tardiness}. The missing operations are handled naturally by the coefficient $a_{i,k}$, which nullifies the contribution of operations that are not required. Constraints~\eqref{eq:milp_c4} and~\eqref{eq:milp_c5} define the domains of the decision variables. The model contains $n^2$ binary variables, $n$ continuous variables, and $n(m+3)$ constraints.

\subsection{Illustrative Example}
\label{subsec:example}

To illustrate the effect of sequencing decisions on total tardiness, consider a small instance with $m = 2$ machines and $n = 5$ orders. Table~\ref{tab:example} reports the processing times and due dates. Order $O_2$ does not require machine $M_1$ and order $O_4$ does not require machine $M_2$; these are the missing operations of the instance.

\begin{table}[t]
\centering
\caption{Processing times ($p_{i,k}$) and due dates ($d_k$) for the illustrative example. A dash denotes a missing operation.}
\label{tab:example}
\begin{tabular}{@{}lccccc@{}}
\toprule
          & $O_1$ & $O_2$ & $O_3$ & $O_4$ & $O_5$ \\
\midrule
$M_1$     & 3     & --    & 2     & 3     & 3     \\
$M_2$     & 4     & 1     & 2     & --    & 2     \\
\midrule
$d_k$     & 4     & 5     & 6     & 8     & 4     \\
\bottomrule
\end{tabular}
\end{table}

\begin{figure}[t]
\centering

\begin{tikzpicture}[
    x=0.55cm,
    y=0.9cm,
    font=\small
]

\draw[black] (0,0) rectangle (12,2.8);

\foreach \x in {0,2,4,6,8,10,12}
{
    \draw[gray!50] (\x,0) -- (\x,2.8);
}

\node[left] at (0,2.05) {$M_1$};
\node[left] at (0,0.75) {$M_2$};

\draw[fill=cyan!50] 
    (0,1.70) rectangle (2,2.40);
\node at (1,2.05) {$O_3$};

\draw[fill=green!50] 
    (2,1.70) rectangle (5,2.40);
\node at (3.5,2.05) {$O_1$};

\draw[fill=orange!60] 
    (5,1.70) rectangle (8,2.40);
\node at (6.5,2.05) {$O_5$};

\draw[fill=violet!50] 
    (8,1.70) rectangle (11,2.40);
\node at (9.5,2.05) {$O_4$};

\draw[fill=cyan!50]
    (0,0.40) rectangle (2,1.10);
\node at (1,0.75) {$O_3$};

\draw[fill=yellow!70]
    (2,0.40) rectangle (3,1.10);
\node at (2.5,0.75) {$O_2$};

\draw[fill=green!50]
    (3,0.40) rectangle (7,1.10);
\node at (5,0.75) {$O_1$};

\draw[fill=orange!60]
    (7,0.40) rectangle (9,1.10);
\node at (8,0.75) {$O_5$};

\foreach \x in {0,2,4,6,8,10,12}
{
    \draw (\x,0) -- (\x,-0.10);
    \node[below] at (\x,-0.10) {\x};
}

\node[below, font=\bfseries] at (6,-0.65) {Time (u.t.)};

\end{tikzpicture}

\caption{Schedule for the sequence
$\Pi=\{3,2,1,5,4\}$ (total tardiness $=11$).}
\label{fig:nonoptimal}

\end{figure}
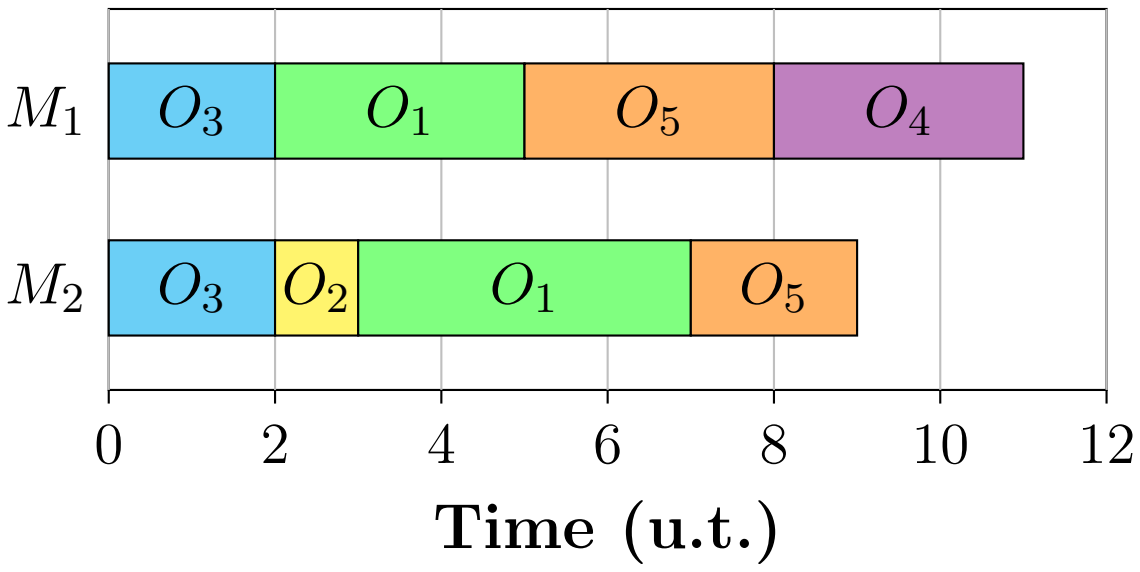

Figure~\ref{fig:nonoptimal} shows the schedule obtained with the sequence $\Pi = \{3,2,1,5,4\}$. Applying
Equation~\eqref{eq:machine_completion}, machine $M_1$ processes orders $O_3$, $O_1$, $O_5$ and $O_4$, while machine $M_2$ processes orders $O_3$, $O_2$, $O_1$ and $O_5$; each machine follows the same sequence and simply skips the orders it does not process. Order $O_1$ finishes at time $5$ on $M_1$ and at time $7$ on $M_2$, so by
Equation~\eqref{eq:order_completion} its completion time is $7$ and, with $d_1 = 4$, its tardiness is $3$. Proceeding in the same way for the remaining orders, $O_5$ and $O_4$ are tardy by $5$ and $3$ units respectively, while $O_2$ and $O_3$ complete on time. The total tardiness of this schedule is therefore $11$ time units.

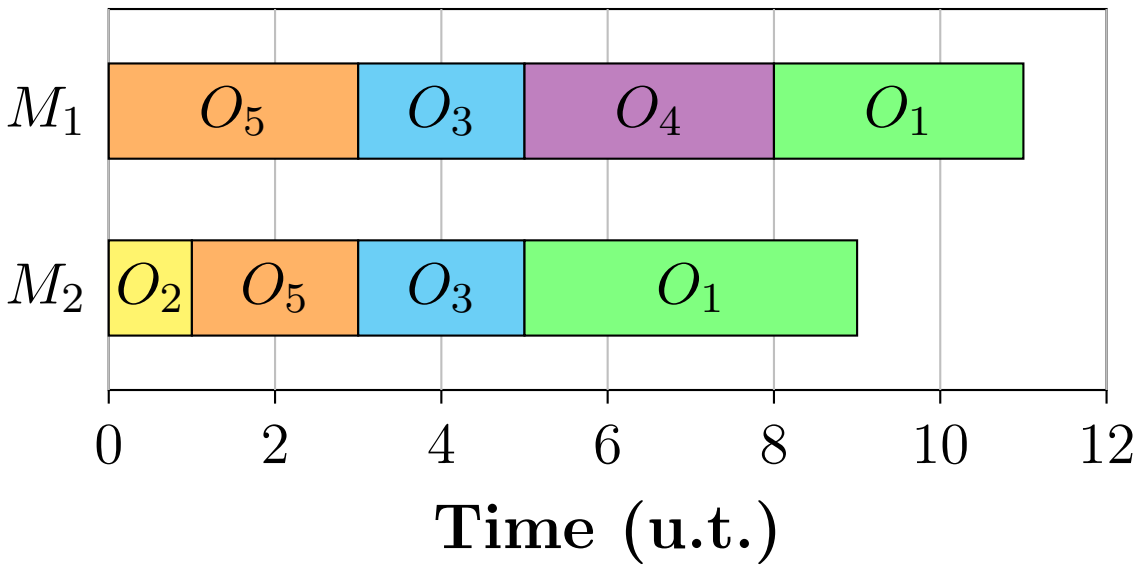
\begin{figure}[H]
\centering

\begin{tikzpicture}[
    x=0.55cm,
    y=0.9cm,
    font=\small
]

\draw[black] (0,0) rectangle (12,2.8);

\foreach \x in {0,2,4,6,8,10,12}
{
    \draw[gray!50] (\x,0) -- (\x,2.8);
}

\node[left] at (0,2.05) {$M_1$};
\node[left] at (0,0.75) {$M_2$};

\draw[fill=orange!60]
    (0,1.70) rectangle (3,2.40);
\node at (1.5,2.05) {$O_5$};

\draw[fill=cyan!50]
    (3,1.70) rectangle (5,2.40);
\node at (4,2.05) {$O_3$};

\draw[fill=violet!50]
    (5,1.70) rectangle (8,2.40);
\node at (6.5,2.05) {$O_4$};

\draw[fill=green!50]
    (8,1.70) rectangle (11,2.40);
\node at (9.5,2.05) {$O_1$};

\draw[fill=yellow!70]
    (0,0.40) rectangle (1,1.10);
\node at (0.5,0.75) {$O_2$};

\draw[fill=orange!60]
    (1,0.40) rectangle (3,1.10);
\node at (2,0.75) {$O_5$};

\draw[fill=cyan!50]
    (3,0.40) rectangle (5,1.10);
\node at (4,0.75) {$O_3$};

\draw[fill=green!50]
    (5,0.40) rectangle (9,1.10);
\node at (7,0.75) {$O_1$};

\foreach \x in {0,2,4,6,8,10,12}
{
    \draw (\x,0) -- (\x,-0.10);
    \node[below] at (\x,-0.10) {\x};
}

\node[below, font=\bfseries] at (6,-0.65) {Time (u.t.)};

\end{tikzpicture}

\caption{Optimal schedule for the same instance, obtained with
$\Pi=\{2,5,3,4,1\}$ (total tardiness $=7$).}
\label{fig:optimal}

\end{figure}

Figure~\ref{fig:optimal} shows the optimal schedule for the same instance, obtained with the sequence $\Pi = \{2,5,3,4,1\}$, whose total tardiness is $7$ time units. Here only order $O_1$ is tardy, by $7$
units, while $O_2$, $O_3$, $O_4$ and $O_5$ all complete on or before their due dates. The improvement is obtained by placing $O_2$ at the head of the sequence. This order requires only machine $M_2$ and has a processing time of a single time unit, so scheduling it first clears it almost immediately and allows every order behind it on $M_2$ to start earlier. It is notable that $O_2$ is not itself tardy in either schedule; what changes is the delay that its position imposes on the orders that follow it.

This example illustrates three features that make the COSPMO difficult. First, the operations of an order are not subject to precedence constraints and may be executed concurrently on different machines. In Figure~\ref{fig:nonoptimal}, order $O_1$ occupies $M_1$ during $[2,5]$ and $M_2$ during $[3,7]$, and these intervals overlap. What couples the machines is Equation~\eqref{eq:order_completion}: an order is complete only when the last of its required operations has finished, so its completion time is governed by the machine that finishes it last. Consequently, improving the sequence on one machine in isolation need not improve the objective.

Second, because each order occupies only the subset of machines that it requires, relocating a single order alters the completion times of every subsequent order on all the machines that they share, which produces strong and non-local interactions between sequencing decisions.

Third, and as the comparison between the two schedules shows, an order that is itself punctual may nonetheless contribute substantially to the total tardiness through the delay it imposes on the orders placed after it. Any search procedure that considers only the orders that are currently late will therefore overlook a class of improving moves. This observation directly motivates the design of the removal operator presented in Section~\ref{subsubsec:strategies}.

\section{Proposed Methodology}
\label{sec:methodology}

This section first presents an overview of the discrete differential evolution algorithm, and afterwards the proposed hybrid approach for the COSPMO is described in detail.

Differential evolution (DE) is a population-based stochastic search method proposed by Storn and Price~\cite{Storn1997}. The traditional DE follows a floating-point encoding scheme and was originally developed for continuous optimisation problems, and consequently it cannot be applied directly to a combinatorial problem whose solutions are permutations. Tasgetiren et al.~\cite{pan2007discrete} proposed a discrete differential evolution (DDE) in which solutions are represented by discrete values, making the framework compatible with combinatorial optimisation problems. In the DDE approach, each solution of the population is considered one by one. The solution under consideration is called the target solution. A mutant solution is generated by perturbing a solution of the population, and a crossover operator is then applied to the mutant and the target solution in order to produce a trial solution. Finally, a selection mechanism compares the objective values of the competing solutions, that is the target and the trial solution, in order to determine which of them survives to the next generation. Usually, the target solution is replaced whenever the trial solution is better.

This paper presents a discrete differential evolution hybridised with a destroy-and-repair local search to address the COSPMO, and hereafter we refer to the proposed approach as \emph{HDDE}. The design is inspired by the HDDE framework of Srivastava et al.~\cite{srivastava2021hybrid}, which reported superior performance on a related single-machine tardiness scheduling problem, and which we adapt here to the multi-machine setting with missing operations. The approach begins with the generation of an initial population, in which one individual is constructed by the earliest due date (EDD) dispatching rule and the remaining individuals are generated at random. The motivation behind seeding the population in this way is to provide a solution of reasonable quality from the outset without sacrificing the diversity required by the evolutionary operators. In each iteration of \emph{HDDE}, a mutant solution is generated by applying a positional perturbation operator to a randomly selected solution of the population. A crossover operator is then applied to the mutant and the target solution, which yields a trial solution; the proportion of positions inherited from the better of the two parents is adjusted according to the difference between their objective values, so that the operator becomes less disruptive as one parent comes to dominate the other. Afterwards, a destroy-and-repair local search is employed on the better of the mutant and the trial solution, but only when that solution is already at least as good as the best solution found so far. The local search is considerably more expensive than the evolutionary operators, and restricting it in this way confines the additional effort to the solutions that are most likely to repay it, leaving the remainder of the computational budget to the evolutionary search. If the resulting solution is unique and better than the target solution, it replaces the target solution in the population. Here a solution is regarded as unique if the number of individuals in the current population sharing its objective value does not exceed a prescribed limit $\kappa$, which prevents the population from converging prematurely onto a small number of distinct objective values. The pseudo-code of \emph{HDDE} is given in Algorithm~\ref{alg:hde}. The solution representation and the fitness evaluation are described next, followed by the individual components of the approach.

\subsection{Solution Representation}
\label{subsec:representation}

A candidate solution is encoded as a \emph{single permutation} of the $n$ customer orders,
\[
  \Pi = \{\pi_1, \pi_2, \dots, \pi_n\},
\]
where $\pi_j$ denotes the order occupying position $j$. This is a direct encoding: the permutation is the sequence in which orders are released to the shop, and every machine processes the orders in that same order.

The representation accommodates missing operations without any additional machinery. When the schedule is decoded, machine $i$ simply traverses $\Pi$ from left to right and processes only those orders for which $a_{i,\pi_j} = 1$, skipping the remainder. Different machines therefore process different numbers of orders, and their busy periods differ, even though they share a common sequence. This is exactly the semantics of Equation~\eqref{eq:machine_completion} and matches the formulation of de~Abreu et~al.~\cite{DEABREU2022101149}, in which each machine follows the same fixed permutation.

It is worth emphasising why a single shared permutation is used rather than $m$ independent machine sequences. Maintaining separate sequences per machine would enlarge the encoding to $m$ permutations and, critically, would permit an order to occupy inconsistent relative positions on different machines. Under the problem definition adopted here, the sequence is a property of the release order of customer orders, not of individual machines; a shared permutation is therefore both the smaller and the semantically correct encoding, and it keeps the search space at $n!$ rather than $(n!)^m$.

Table~\ref{tab:representation_example} illustrates the decoding of a solution for a problem with five orders ($O_1$--$O_5$) on three machines ($M_1$--$M_3$), where $O_2$ does not require $M_1$ and $O_4$ does not require $M_3$. The encoded permutation is $\Pi = \{O_3, O_1, O_5, O_2, O_4\}$.

\begin{table}[t]
\centering
\caption{Decoding of the permutation $\Pi = \{O_3, O_1, O_5, O_2, O_4\}$. Each machine follows the same order, processing only its required operations.}
\label{tab:representation_example}
\begin{tabular}{ll}
\toprule
Machine & Processing sequence obtained by decoding $\Pi$ \\
\midrule
$M_1$ & $O_3 \rightarrow O_1 \rightarrow O_5 \rightarrow O_4$
        \quad ($O_2$ skipped) \\
$M_2$ & $O_3 \rightarrow O_1 \rightarrow O_5 \rightarrow O_2
        \rightarrow O_4$ \\
$M_3$ & $O_3 \rightarrow O_1 \rightarrow O_5 \rightarrow O_2$
        \quad ($O_4$ skipped) \\
\bottomrule
\end{tabular}
\end{table}

Because every operator described in this section acts on $\Pi$ directly, permutation feasibility --- each order appearing exactly once --- is the only structural constraint that must be preserved, and all operators are designed to maintain it.

\subsection{Fitness Evaluation}
\label{subsec:fitness}

The quality of a candidate solution is measured by the total tardiness objective of Equation~\eqref{eq:objective}. Evaluation proceeds by a single sweep of the permutation: running completion times are maintained for each machine and updated according to Equation~\eqref{eq:machine_completion}, the overall completion time of each order is taken as the maximum across its required machines (Equation~\eqref{eq:order_completion}), and its tardiness is accumulated according to Equation~\eqref{eq:tardiness}.

The fitness of a solution is its total tardiness, so the problem is treated throughout as a minimisation problem and lower values are preferred. A complete evaluation requires $O(nm)$ operations. Since fitness evaluation is by far the most frequently executed routine --- invoked millions of times per run, and once per candidate insertion position inside the local search of Section~\ref{subsec:localsearch} --- its cost dominates the overall runtime of the algorithm, a point returned to in Section~\ref{subsubsec:complexity}.

\subsection{Hybrid Discrete Differential Evolution with Destroy-and-Repair Local Search}
\label{subsec:hde}

Having described the solution representation and the fitness function, we now specify the components of \emph{HDDE} and fix the notation used throughout the remainder of this section.

The algorithm maintains a population $\mathcal{P}$ of $P$ permutations. At every generation each slot of the population is considered in turn and is referred to as the \emph{target}, denoted $\Pi^{\mathrm{tgt}}$. The solution obtained by perturbing a randomly selected member of the population is the \emph{mutant}, $\Pi^{\mathrm{mut}}$, and the solution obtained by recombining the mutant with the target is the \emph{trial} solution, $\Pi^{\mathrm{tri}}$. The better of these two is called the \emph{base} solution, $\Pi^{\mathrm{base}}$, and it is this solution that is passed to the local search. The solution that emerges from the local search, and that subsequently competes for the target slot, is referred to as the \emph{candidate}, $\Pi^{\mathrm{cand}}$. Throughout, $\Pi^{*}$ and $Z^{*}$ denote the best permutation found so far and its objective value.

The complete procedure is given in Algorithm~\ref{alg:hde}. Its components are described in the remainder of this section: the initialisation of the population, the mutation and crossover operators, the destroy-and-repair local search together with the rule governing its invocation, and the selection and replacement mechanism. The tunable parameters introduced along the way are collected in Table~\ref{tab:de_params}, and the procedure used to calibrate them is described in Section~\ref{subsubsec:tuning}.

\begin{algorithm}[t]
\caption{Hybrid Differential Evolution for COSPMO}
\label{alg:hde}
\begin{algorithmic}[1]
\Require Instance $(n, m, p, d, a)$; parameters
         $\alpha, \tau, \delta_{\min}, \delta_{\max}, \beta, \kappa$
\Ensure  Best permutation found, $\Pi^{*}$
\State $P \gets \lfloor \alpha \cdot n \rfloor$
       \Comment{population size scales with instance size}
\State Initialise population $\mathcal{P}$
       \Comment{EDD seed $+$ random individuals, Sec.~\ref{subsubsec:init}}
\State $\Pi^{*} \gets \arg\min_{\Pi \in \mathcal{P}} Z(\Pi)$;\;
       $Z^{*} \gets Z(\Pi^{*})$
\While{termination criterion not met}
  \For{$t \gets 1$ \textbf{to} $P$}
     \State $r \gets$ uniformly random index in $\{1,\dots,P\}$
     \State $\Pi^{\mathrm{mut}} \gets \textsc{Perturb}(\mathcal{P}_r)$
            \Comment{ mutation, Sec.~\ref{subsubsec:mutation}}
     \State $\Pi^{\mathrm{tri}} \gets
            \textsc{Crossover}(\mathcal{P}_t, \Pi^{\mathrm{mut}})$
            \Comment{AUOBX, Sec.~\ref{subsubsec:crossover}}
     \State update $\Pi^{*}, Z^{*}$ if either improves on $Z^{*}$
     \State $\Pi^{\mathrm{base}} \gets$ better of
            $\Pi^{\mathrm{mut}}, \Pi^{\mathrm{tri}}$
     \State $\Pi^{\mathrm{cand}} \gets \Pi^{\mathrm{base}}$
     \If{$Z(\Pi^{\mathrm{base}}) \leq \tau \cdot Z^{*}$}
        \Comment{selective invocation, Sec.~\ref{subsubsec:trigger}}
        \State $\Pi^{\mathrm{cand}} \gets
               \textsc{DestroyRepair}(\Pi^{\mathrm{base}})$
               \Comment{Algorithm~\ref{alg:dr}}
     \EndIf
     \State update $\Pi^{*}, Z^{*}$ if $\Pi^{\mathrm{cand}}$ improves
            on $Z^{*}$
     \State \textsc{Replace}$(\mathcal{P}, t, \Pi^{\mathrm{cand}})$
            \Comment{Sec.~\ref{subsec:selection}}
  \EndFor
\EndWhile
\State \Return $\Pi^{*}$
\end{algorithmic}
\end{algorithm}

\subsubsection{Population Initialisation}
\label{subsubsec:init}

The population size is not fixed a priori but scaled with the instance size as $P = \lceil \alpha \cdot n \rceil$, where $\alpha$ is a tunable ratio. This follows the convention adopted by de~Abreu et~al.~\cite{DEABREU2022101149} and allows a single parameter setting to remain sensible across the wide range of instance sizes considered.

One individual is seeded with the schedule produced by the Earliest Due Date (EDD) priority rule, which orders customer orders by non-decreasing due date. EDD is well suited to a tardiness objective and provides a strong starting point at negligible cost. The remaining $P-1$ individuals are generated as uniformly random permutations using the Fisher--Yates shuffle.

Every randomly generated individual is subjected to the diversity check described in Section~\ref{subsec:selection} before being admitted, so that the initial population does not contain an excessive number of individuals sharing the same objective value. Seeding with a single constructive heuristic plus random individuals mirrors the initialisation used by the reference BRKGA, which keeps the comparison in Section~\ref{sec:experiments} focused on the search mechanism rather than on differences in initialisation strength.

\subsubsection{Mutation}
\label{subsubsec:mutation}

Mutation supplies the exploratory component of the search. Because solutions are permutations, the arithmetic difference operator of canonical DE is replaced by a randomised positional perturbation operator.

Given a randomly selected population member, the operator draws three positions $u$, $v$, and $w$ uniformly at random from $\{1,\dots,n\}$ and applies two successive transpositions: first the orders at positions $u$ and $v$ are exchanged, then the orders at positions $u$ and $w$ are exchanged. The composition of two transpositions sharing a common position realises a three-element cyclic relocation when the indices are distinct, and degenerates gracefully to a simple swap or to the identity when they coincide.

The operator is deliberately lightweight. It touches at most three positions, preserves permutation feasibility by construction, and runs in $O(1)$ time, so it can be applied at every one of the millions of iterations performed in a run without dominating the computational budget. Its role is to supply small, unbiased structural
diversification; the exploitation of promising regions is delegated entirely to the crossover and, above all, to the local search of Section~\ref{subsec:localsearch}.

\subsubsection{Adaptive Uniform Order-Based Crossover}
\label{subsubsec:crossover}

Trial solutions are produced by an Adaptive Uniform Order-Based Crossover (AUOBX), which extends the uniform order-based crossover of Syswerda~\cite{Syswerda1989} with a fitness-dependent inheritance ratio.

Let $f_t = Z(\mathcal{P}_t)$ and $f_m = Z(\Pi^{\mathrm{mut}})$ denote the total tardiness of the target and the mutant respectively, and let $\Pi^{+}$ and $\Pi^{-}$ denote the better and the worse of the two. The inheritance ratio assigned to the better parent is

\begin{equation}
  \rho \;=\; \frac{1}{2}
    \;+\; \frac{1}{2}\cdot
    \frac{\lvert f_t - f_m \rvert}
         {\max\{f_t,\, f_m\}},
  \qquad \rho \in [0.5,\,1].
  \label{eq:auobx_rho}
\end{equation}

A set of $\lfloor \rho \, n \rfloor$ positions is then selected uniformly at random without replacement. The orders occupying those positions in $\Pi^{+}$ are copied into the corresponding positions of the offspring. The remaining positions are filled, from left to right, with the orders not yet present, taken in the relative order in which they appear in $\Pi^{-}$. This construction guarantees that every order appears exactly once, so permutation feasibility is preserved.

The adaptive ratio~\eqref{eq:auobx_rho} has an intuitive interpretation. When the two parents are of comparable quality, $\rho \to 0.5$ and the operator behaves like a balanced uniform order-based crossover, mixing both parents evenly. When one parent is markedly better, $\rho \to 1$ and the offspring inherits most of its positional structure from that parent, so that a clearly superior schedule is not disrupted by recombination with a weak partner. The operator therefore modulates its own disruptiveness according to the state of the search, without requiring an additional parameter.

\paragraph{Illustrative example.}
Consider five orders with
$\Pi^{-} = [1,\,2,\,3,\,4,\,5]$ and
$\Pi^{+} = [3,\,1,\,4,\,5,\,2]$, and suppose the selected positions are
$\{2, 4\}$. The offspring inherits the orders occupying those positions
in $\Pi^{+}$, namely orders 1 and 5:
\[
  \text{offspring (partial)}: \quad [\,\_\,,\ 1,\ \_\,,\ 5,\ \_\,].
\]
The unused orders $\{2,3,4\}$ are then inserted into the vacant positions in the relative order in which they occur in $\Pi^{-}$, giving
\[
  \text{offspring (final)}: \quad [\,2,\ 1,\ 3,\ 5,\ 4\,].
\]
Each order appears exactly once, confirming feasibility.

\subsection{Destroy-and-Repair Local Search}
\label{subsec:localsearch}

Intensification is provided by a destroy-and-repair local search of the ruin-and-recreate type~\cite{Schrimpf2000}, a scheme closely related to iterated greedy algorithms~\cite{RUIZ20072033} and to the large neighbourhood search framework of Ropke and Pisinger~\cite{Ropke2006}. A subset of orders is removed from the incumbent permutation and then reinserted greedily, producing a neighbourhood that is substantially larger than that of classical swap or insertion moves while remaining tractable to explore.

Each invocation performs the four steps summarised in Algorithm~\ref{alg:dr}: determine how many orders are to be removed, select which orders these are, reinsert them one at a time at their cost-minimising positions, and accept the reconstructed permutation if it does not worsen the objective. The second of these steps is the principal design decision, since it determines which region of the schedule the local search acts upon, and it is described in Section~\ref{subsubsec:strategies}.

\begin{algorithm}[t]
\caption{Destroy-and-repair local search}
\label{alg:dr}
\begin{algorithmic}[1]
\Require Permutation $\Pi$; parameters
         $\delta_{\min}, \delta_{\max}, \beta$
\Ensure  Possibly improved permutation
\State $z_{0} \gets Z(\Pi)$
\State $d \gets$ uniformly random integer in
       $[\,\max\{2, \lfloor \delta_{\min} n \rfloor\},\;
          \lfloor \delta_{\max} n \rfloor\,]$
       \Comment{destroy size, Sec.~\ref{subsubsec:destroysize}}
\State compute $T_{\pi_j}$ for every position $j$ of $\Pi$
\ForAll{positions $j = 1, \dots, n$}
   \State $w_j \gets (T_{\pi_j} + 1)
          \bigl(1 + \beta\,(n-j)/n\bigr)$
          \Comment{Eq.~\eqref{eq:tardiness_weight}}
\EndFor
\State $R \gets$ $d$ orders sampled without replacement by
       roulette wheel on $w$
       \Comment{Sec.~\ref{subsubsec:strategies}}
\State $\Pi' \gets \Pi$ with the orders of $R$ deleted
\State shuffle $R$ uniformly at random
\ForAll{$o \in R$}
   \State insert $o$ into $\Pi'$ at the position minimising
          $Z(\Pi')$
\EndFor
\State $z_{1} \gets Z(\Pi')$
\If{$z_{1} \leq z_{0}$}
   \State \Return $\Pi'$
       \Comment{accepted; equal-cost moves permitted}
\Else
   \State \Return $\Pi$
       \Comment{non-improving outcome discarded}
\EndIf
\end{algorithmic}
\end{algorithm}

\subsubsection{Selective Invocation}
\label{subsubsec:trigger}
The local search is considerably more expensive than the evolutionary operators, since the repair phase evaluates the objective once for every candidate insertion position. Applying it at every iteration would be prohibitive. It is therefore invoked selectively: a base solution is refined only when

\begin{equation}
  Z(\Pi^{\mathrm{base}}) \;\leq\; \tau \cdot Z^{*},
  \label{eq:trigger}
\end{equation}

where $Z^{*}$ is the incumbent best objective value and $\tau \geq 1$ is a tunable threshold. The parameter $\tau$ governs the balance between the evolutionary and the local-search components of the algorithm. Setting $\tau = 1$ restricts refinement to solutions that already match or improve upon the incumbent, so local search fires rarely and most of the computational budget is spent on evolutionary iterations. Larger values admit a wider band of near-incumbent solutions and shift effort towards intensification. Because the appropriate balance is not obvious a priori, $\tau$ is treated as a tunable parameter and calibrated automatically (Section~\ref{subsubsec:tuning}).

\subsubsection{Destroy Size}
\label{subsubsec:destroysize}

The number of orders removed per invocation is drawn uniformly at random from $[\max\{2, \lfloor \delta_{\min} n \rfloor\},\, \lfloor \delta_{\max} n \rfloor]$, where $\delta_{\min}$ and $\delta_{\max}$ are tunable fractions of the instance size. Expressing the destroy size as a fraction of $n$ keeps the perturbation strength proportional to the problem size, and randomising within the interval prevents the search from repeatedly generating the same neighbourhood structure. A lower bound of two orders is enforced so that the operator always performs a meaningful relocation.

\subsubsection{Removal Rule}
\label{subsubsec:strategies}

Once the number of orders to be removed has been fixed, it remains to decide which orders these are. This is the principal design decision of the local search, since it determines the region of the schedule on which the repair effort is spent. Orders are selected by roulette-wheel sampling without replacement, using the weight 
\begin{equation}
  w_j \;=\; \bigl( T_{\pi_j} + 1 \bigr)
            \left( 1 + \beta \cdot \frac{n-j}{n} \right),
  \qquad j = 1, \dots, n,
  \label{eq:tardiness_weight}
\end{equation}

\noindent
where $T_{\pi_j}$ is the tardiness of the order occupying position $j$ and $\beta \geq 0$ is a tunable positional coefficient. The weight combines two sources of information.

The first factor biases removal towards orders that are themselves tardy, which are the orders contributing directly to the objective. The additive constant is not merely a numerical safeguard: without it, every punctual order would receive a weight of exactly zero and could never be selected. Such orders would then be frozen in place for the entire search, even though relocating one of them is at times the only way to allow a tardy order to be brought forward. The constant also prevents the rule from degenerating into a near-deterministic procedure that repeatedly removes the same few worst offenders, a behaviour that causes the local search to revisit the same neighbourhoods.

The second factor introduces a preference for earlier positions, decaying linearly from $1 + \beta$ at the head of the sequence to approximately unity at its end. The rationale follows from Equation~\eqref{eq:machine_completion}: the completion time of an order accumulates the processing times of every preceding order that shares a machine with it, so an order placed early contributes to the completion time of every subsequent order on those machines. An order may therefore finish well before its own due date and still be responsible for the lateness of several others. Such an order is referred to here as a \emph{blocker}. Because its own tardiness is zero, no rule based on tardiness alone can ever select it, and the improving move that consists of relocating it is unreachable. The positional factor makes such orders eligible. Setting $\beta = 0$ recovers pure tardiness-proportional removal and, with it, this blind spot.

The illustrative example of Section~\ref{subsec:example} exhibits precisely this situation. Order $O_2$ is punctual in both schedules considered there, yet moving it from the interior of the sequence to its head reduces the total tardiness from $11$ to $7$ time units. The entire improvement is attributable to an order that a tardiness-based rule would never have removed.

\subsubsection{Repair by Best Insertion}

After removal, the extracted orders are reinserted one at a time in a randomised order. For each order, every position in the current sequence is evaluated and the position yielding the lowest total tardiness is selected. Randomising the reinsertion sequence prevents a systematic bias towards any particular ordering of the removed orders and increases the variety of solutions generated across invocations.

The orders awaiting reinsertion are held at the tail of the working array rather than being discarded, so that the working solution remains a complete and valid permutation of all $n$ orders at every step of the repair. Every candidate insertion can therefore be evaluated with the same objective function used elsewhere in the algorithm, and no separate evaluator for partial schedules is required.

Exhaustive best insertion is used in preference to a cheaper first-improvement rule because the repair phase determines the quality of the entire neighbourhood: an inaccurate reconstruction would waste the information gained by an informed removal. The resulting cost is analysed in Section~\ref{subsubsec:complexity}.

\subsubsection{Acceptance}

The reconstructed permutation replaces the incumbent whenever its total tardiness does not exceed that of the incumbent; otherwise it is discarded and the incumbent is left untouched. The local search is therefore monotone, in the sense that it can never return a solution worse than the one supplied to it.

Admitting solutions of equal cost permits lateral movement across plateaux of the objective landscape. Such plateaux are common in tardiness problems, since any reordering of orders that are all comfortably early leaves the objective unchanged, and a strictly improving acceptance rule would confine the search to a single point on each plateau.

\subsection{Selection, Replacement, and Diversity Control}
\label{subsec:selection}

Once a candidate solution has been produced, it competes for admission into the population. Four mechanisms govern this stage, and they are applied in the order given below.

\paragraph{Diversity control.}
Evolutionary algorithms are prone to premature convergence, in which the population collapses onto a narrow region of the search space~\cite{Sareni1998}. Two checks are applied before any candidate is admitted. First, a candidate is rejected if the population already contains $\kappa$ individuals sharing its objective value, where $\kappa$ is a tunable cap; limiting the multiplicity of any single objective value keeps the population spread across distinct cost levels. Second, a candidate is rejected if it is identical, position by position, to an individual already present. The first check preserves diversity of objective value and the second diversity of structure, since distinct permutations may share the same total tardiness. A candidate failing either check is discarded and no replacement occurs.

\paragraph{Stagnation escape.}
The generation at which each population slot was last updated is recorded. If a slot has remained unchanged for more than $G_{\mathrm{stag}}$ generations and does not currently hold the lowest objective value in the population, it is overwritten by the current candidate, provided the candidate has passed the diversity checks. We set $G_{\mathrm{stag}} = 300\,000$, that is one twentieth of $G_{\max}$, so that a slot must be demonstrably inert over a substantial portion of the run before it is recycled.

This rule differs from the replacement rules below in that it does not require the candidate to be an improvement. Its purpose is to recycle slots that have ceased to contribute to the search rather than to propagate quality, and it therefore takes precedence over them: a slot identified as stagnant is overwritten regardless of whether the candidate would otherwise have been accepted. The individual currently holding the lowest objective value is explicitly exempt and is never displaced by this mechanism. The rule provides a lightweight alternative to the full population restart used by some metaheuristics~\cite{DEABREU2022101149}, acting on individual slots rather than on the population as a whole. If the candidate fails the diversity checks, the slot is left unchanged and its counter is not reset, so that the attempt is repeated with a new candidate at the following generation.

\paragraph{Greedy replacement.}
If the stagnation rule did not apply, the candidate replaces the target individual whenever its total tardiness is strictly lower than that of the target.

\paragraph{Replacement of the worst individual.}
If the candidate fails to improve upon its own target, it is not immediately discarded. The individual with the highest objective value in the population is identified, and if the candidate improves upon that individual it replaces it instead. This ensures that a solution of genuine merit is not lost merely because the particular target from which it was generated happened to be strong, and it accelerates the removal of weak individuals from the population.

Apart from the stagnation rule, which is invoked rarely by construction, these mechanisms are monotone: every admitted candidate is strictly better than the individual it displaces.

\subsubsection{Parameter Tuning}
\label{subsubsec:tuning}

The framework exposes the six tunable parameters listed in Table~\ref{tab:de_params}. All of them are calibrated automatically using the \texttt{IRACE} package~\cite{LopezIbanez2016}, which implements iterated racing for algorithm configuration. Using an automated procedure rather than manual tuning removes a source of experimenter bias and mirrors the methodology adopted by de~Abreu et~al.~\cite{DEABREU2022101149} for the reference BRKGA, which keeps the comparison reported in Section~\ref{sec:experiments} even-handed.

\begin{table}[htbp]
\centering
\caption{Tunable parameters of the proposed \emph{HDDE} framework and the values selected by automatic calibration.}
\label{tab:de_params}
\begin{tabular}{llp{5.4cm}c}
\toprule
Symbol & Name & Role & Value \\
\midrule
$\alpha$        & Population ratio &
  Population size is $P = \lceil \alpha n \rceil$ & 2.0 \\
$\tau$          & Local-search trigger &
  Local search is invoked when
  $Z(\Pi^{\mathrm{base}}) \leq \tau Z^{*}$ & 1.00 \\
$\delta_{\min}$ & Minimum destroy fraction &
  Lower bound on the destroy size, as a fraction of $n$ & 0.02 \\
$\delta_{\max}$ & Maximum destroy fraction &
  Upper bound on the destroy size, as a fraction of $n$ & 0.04 \\
$\beta$         & Blocker coefficient &
  Positional bias in the removal weight,
  Eq.~\eqref{eq:tardiness_weight} & 0.45 \\
$\kappa$        & Duplicate cap &
  Maximum number of individuals sharing one objective value & 3 \\
\bottomrule
\end{tabular}
\end{table}

Calibration was performed on a stratified subsample of the benchmark containing one instance from each of the $64$ design cells, so that every combination of $n$, $m$, $TF$, $RDD$ and $\Theta$ is represented exactly once and no instance size or due-date regime dominates the racing. A budget of $10\,000$ configuration--instance evaluations was allowed, matching the budget reported for the reference BRKGA~\cite{DEABREU2022101149}. Each evaluation was granted a size-dependent time cap of $m \times n / 8$ seconds, so that larger instances received proportionally more evaluation time during tuning as well. The resulting elite configuration is $\alpha = 2.0$, $\tau = 1.00$, $\delta_{\min} = 0.02$, $\delta_{\max} = 0.04$, $\beta = 0.45$ and $\kappa = 3$, and these values are used unchanged in every experiment reported in Section~\ref{sec:experiments}.

The calibrated value $\tau = 1.00$ is worth noting, since it restricts the local search to candidates that already match or improve upon the incumbent. Intensification is therefore applied sparingly, and the greater part of the computational budget is spent on evolutionary iterations rather than on the more expensive neighbourhood search.

\subsubsection{Termination}
\label{subsubsec:termination}

The search terminates when either a maximum number of generations $G_{\max}$ or a wall-clock time limit is reached, whichever occurs first. Following the convention adopted by de~Abreu et~al.~\cite{DEABREU2022101149}, the time limit is set to $m \times n / 2$ seconds, so that every method compared in Section~\ref{sec:experiments} is granted the same computational budget on every instance.

The generation limit is set to $G_{\max} = 6\,000\,000$. This value was established from a preliminary convergence study: on every instance size the incumbent objective value ceased to improve appreciably well before this limit was approached, so $G_{\max}$ provides roughly an order of magnitude more generations than convergence requires.

In practice it is the generation limit, and not the time limit, that binds on every instance of the benchmark. The proposed algorithm converges and halts having consumed on average only $10.7\%$ of the allotted budget --- a mean execution time of $74.97$~s against a mean budget of $703.13$~s, an effective speed-up of approximately $9.4$ times. The comparison reported in Section~\ref{sec:experiments} is therefore \emph{conservative} with respect to the competing methods, which consume their full allotted time: the proposed algorithm attains the reported solution quality using approximately one tenth of the computational effort available to it. Observed execution times are reported alongside the corresponding budgets in Section~\ref{sec:experiments}.

The incumbent best solution is monitored continuously and updated whenever an improvement is found, so that the best schedule discovered during the run is returned regardless of which criterion terminates the search.

\subsubsection{Computational Complexity}
\label{subsubsec:complexity}

A single fitness evaluation requires $O(nm)$ operations (Section~\ref{subsec:fitness}). The mutation operator is $O(1)$ and the crossover operator is $O(n)$, while the diversity check scans the population and is $O(P)$ in the typical case. An evolutionary iteration that does not invoke the local search therefore costs $O(nm + P)$, dominated by the two fitness evaluations it performs.

The destroy-and-repair local search is markedly more expensive. Removing $d$ orders and reinserting them by exhaustive best insertion requires $d$ insertion rounds, each evaluating up to $O(n)$ candidate positions, and each such evaluation costs $O(nm)$. A single invocation therefore costs $O(d\,n^{2}m)$, with $d \leq \lfloor \delta_{\max} n \rfloor$. The selection of the $d$ positions to remove is $O(n^{2})$ in the worst case and is dominated by the repair phase.

This disparity, which amounts to several orders of magnitude between an evolutionary iteration and a single local-search invocation, is what motivates the selective invocation rule of Section~\ref{subsubsec:trigger}. It also explains why $\tau$ exerts a pronounced influence on the number of generations completed within a fixed time budget, and hence why it is included among the parameters calibrated automatically.

\section{Computational Experiments}
\label{sec:experiments}

\subsection{Experimental Environment}

All computational experiments were performed on a system equipped with a 13th Gen Intel Core i5-13500 processor running at 2.50~GHz and 16~GB of RAM, under the Ubuntu operating system, and the proposed approach was implemented in the C programming language. The results reported for the benchmark methods are those published by de~Abreu et~al.~\cite{DEABREU2022101149}, which were obtained on an Intel Core i7-8700 processor at 3.20~GHz with 32~GB of RAM. Since the two sets of experiments were not carried out on the same machine, the comparison of execution times reported in this section should be read as indicative rather than exact.

Since the proposed algorithm contains stochastic components, each benchmark instance was solved five independent times using different random seeds, following the convention of de~Abreu et~al.~\cite{DEABREU2022101149}. The value reported for each instance is the average of the objective values obtained over these five runs, so that the comparison with the benchmark methods, whose published results were obtained in the same way, is made on a like-for-like basis.

The stopping rule is that of Section~\ref{subsubsec:termination}: the search halts on reaching either $G_{\max} = 6\,000\,000$ generations or a wall-clock limit of $(m \times n )/ 2$ seconds, whichever occurs first. In practice the generation limit binds on every instance, so the algorithm terminates having used on average $74.97$~s against a mean allotted budget of $703.13$~s, that is $10.7\%$ of the budget available to it. At the end of each run the best schedule identified was recorded for subsequent analysis. 

\subsection{Benchmark Instances}

The computational experiments are conducted on the benchmark set introduced by de~Abreu et~al.~\cite{DEABREU2022101149}, which was specifically designed to evaluate scheduling algorithms under varying levels of problem complexity and missing-operation density. The instances are publicly available and have been adopted as the standard test bed for the COSPMO in the literature.

\paragraph{Instance Generation.}
The benchmark instances were generated by de~Abreu et~al.~\cite{DEABREU2022101149} following the procedures of Lee~\cite{Lee2013} and Framinan and Perez-Gonzalez~\cite{Framinan2018}, and are used here without modification. Processing times are drawn independently from a discrete uniform distribution $\mathcal{U}[1, 100]$. Due dates are generated using two control parameters: the tardiness factor ($\mathit{TF}$), which governs the overall tightness of the due dates, and the relative due date range ($\mathit{RDD}$), which controls their dispersion. Together these parameters allow the benchmark set to represent scheduling environments ranging from loosely constrained, with generous and widely spread due dates, to highly pressured, with tight and narrowly spread ones. Missing operations are introduced through the binary machine-assignment matrix $a_{i,k}$, whose density parameter $\Theta$ gives the proportion of order--machine pairs for which no processing is required; a value of $\Theta = 60\%$ therefore leaves $40\%$ of the operations present. It is guaranteed that every order requires at least one operation.

\paragraph{Problem Dimensions.}
Four order sizes and two machine configurations are considered:
\begin{equation}
    n \in \{100,\ 150,\ 200,\ 300\}, \qquad m \in \{5,\ 10\}.
    \label{eq:dimensions}
\end{equation}
Each of the three instance-control parameters is set at two levels:
\begin{equation}
    \mathit{TF} \in \{0.35,\ 0.65\}, \quad
    \mathit{RDD} \in \{0.35,\ 0.65\}, \quad
    \Theta       \in \{60\%,\ 80\%\}.
    \label{eq:param_levels}
\end{equation}

\begin{table}[htbp]
\centering
\caption{Structure of the benchmark test bed \protect\cite{DEABREU2022101149}.}
\label{tab:benchmark}
\begin{tabular}{lll}
\toprule
Parameter & Levels & Description \\
\midrule
Orders ($n$)                     & 100, 150, 200, 300 & Problem scale \\
Machines ($m$)                   & 5, 10              & Machine configuration \\
Tardiness factor ($\mathit{TF}$) & 0.35, 0.65         & Due-date tightness \\
Due-date range ($\mathit{RDD}$)  & 0.35, 0.65         & Due-date dispersion \\
Density ($\Theta$)               & 60\%, 80\%         & Missing-operation level \\

\midrule
\textbf{Total instances}         & \textbf{640}       & \\
\bottomrule
\end{tabular}
\end{table}

\paragraph{Coverage and Diversity.}
The full factorial design of the benchmark set is intended to cover a wide range of scheduling conditions. The two levels of $\mathit{TF}$ represent environments in which orders face either a moderate or a severe risk of being tardy, while the two levels of $\mathit{RDD}$ distinguish instances whose due dates are tightly clustered from those in which they are widely dispersed. The density parameter $\Theta$ introduces structural variation into the machine-assignment matrix: at $\Theta = 60\%$ each order requires, on average, $40\%$ of the machines, whereas at $\Theta = 80\%$ only $20\%$ are required, so that machine workloads become sparser and more uneven and the orders share fewer machines with one another. The lower value therefore yields instances closer to the classical customer order scheduling problem without missing operations, while the higher value accentuates the effect that distinguishes the variant studied here. Taken together, these factors make the benchmark set a suitable testbed for assessing the robustness of an algorithm across different problem structures and levels of operational complexity.

\subsection{Performance Measures}

Four complementary indicators are used to evaluate the proposed algorithms in terms of solution quality, consistency, and computational efficiency.

\paragraph{Total Tardiness.}
The primary measure is the total tardiness obtained on each benchmark instance, which directly reflects the objective defined in Equation~\eqref{eq:objective}. For each instance, both the best and average total tardiness values over five independent runs are recorded.

\paragraph{Relative Deviation Index.}
To enable fair comparisons across instance groups of different scales, the Relative Deviation Index (RDI) of de~Abreu et~al.~\cite{DEABREU2022101149} is adopted. The RDI normalises solution quality with respect to the best and worst solutions found across all competing methods:
\begin{equation}
    \text{RDI} =
    \begin{cases}
        0, & \text{if } T_{\text{best}} = T_{\text{worst}}, \\[6pt]
        \displaystyle
        100 \times \frac{T - T_{\text{best}}}
                        {T_{\text{worst}} - T_{\text{best}}},
        & \text{otherwise,}
    \end{cases}
    \label{eq:rdi}
\end{equation}

where $T$ is the tardiness obtained by the method under evaluation, $T_{\text{best}}$ is the smallest tardiness found among all competing methods for that instance, and $T_{\text{worst}}$ is the largest. An RDI of zero indicates that the method matched the best known result; higher values reflect proportionally worse performance.

\paragraph{Success Rate.}
The Success Rate (SR) measures the percentage of instances for which a method achieved the best result, either exclusively or tied with another method:
\begin{equation}
    \text{SR} = 100 \times \frac{N_{\text{best}}}{N_{\text{inst}}},
    \label{eq:sr}
\end{equation}

where $N_{\text{best}}$ is the number of instances on which the method attained the best solution and $N_{\text{inst}}$ is the total number of instances. A higher SR indicates greater consistency across the benchmark set.

\paragraph{Computational Time.}
Wall-clock runtime per instance is recorded to assess the practical efficiency of each approach. Taken together, these four measures provide a comprehensive and balanced evaluation of algorithmic performance across the 640 benchmark instances.

\subsection{Methods Under Comparison}

The proposed hybrid discrete differential evolution algorithm, denoted \emph{HDDE}, is the contribution of this work. It is compared against the ten methods evaluated by de~Abreu et~al.~\cite{DEABREU2022101149} on the same benchmark, namely the earliest due date (EDD) priority rule; the FP algorithm and the JPO20 matheuristic of Framinan and Pérez-González~\cite{Framinan2018}; the NEH-based constructive algorithm and the discrete differential evolution algorithm (DE) of Prata et al.~\cite{de2022differential}, the latter developed for a closely related environment with sequence-dependent setup times; the order modified due date (OMDD) heuristic of Lee~\cite{Lee2013}; and the mixed-integer linear programming (MILP) model, the constraint programming (CP) model, the size-reduction matheuristic with $Q = 2$ (SR2) and the biased random-key genetic algorithm (BRKGA) of de~Abreu et~al.~\cite{DEABREU2022101149}.

The results reported for these ten methods are those published by de~Abreu et~al.~\cite{DEABREU2022101149}, obtained under the time limit of $(m \times n) / 2$ seconds described in Section~\ref{subsubsec:termination}; they are reproduced here rather than recomputed, and the corresponding formulations and implementation details are given in that work. Only the results of \emph{HDDE} were produced in the present study. Since every method is evaluated on the same 640 instances under the same time limit, the comparison of solution quality is made on a like-for-like basis. The inclusion of DE is of particular interest, as it allows the improvement attributable to the proposed hybridisation to be separated from the use of a differential evolution framework as such.

The performance of all methods is evaluated using total tardiness, Relative Deviation Index (RDI), Success Rate (SR), and computational time. Because RDI is defined relative to the best and worst results obtained by the \emph{set} of methods under comparison (Equation~\eqref{eq:rdi}), all RDI values reported here were recomputed from the per-instance objective values of all eleven methods, rather than reproduced from the figures published for the ten-method comparison of de~Abreu et~al.~\cite{DEABREU2022101149}. Including an additional method that attains new best values on a substantial share of instances necessarily raises the deviation recorded for every other method, so the two sets of figures are not directly interchangeable. Since \emph{HDDE} is a stochastic algorithm, each benchmark instance was solved five independent times using different random seeds, and the average results are reported.

\subsection{Comparative Results}

Table~\ref{tab:rdi_avg} reports the average RDI values obtained by all compared methods across the eight instance groups, where lower values indicate solutions closer to the best-known result for each instance. Table~\ref{tab:rdi_tf_rdd} further reports the average RDI values obtained by each method across the four combinations of tardiness factor ($\mathit{TF}$) and relative due date range ($\mathit{RDD}$), which together control how tight and how dispersed customer due dates are.

\begin{table}[htbp]
\centering
\caption{Average RDI values obtained by the compared methods.}
\label{tab:rdi_avg}
\resizebox{\textwidth}{!}{
\begin{tabular}{ccccccccccccc}
\toprule
$n$ & $m$ & EDD & FP & NEH & OMDD & MILP & CP & JPO20 & SR2 & DE & BRKGA & HDDE \\
\midrule
100 & 5 & 97.44 & 52.63 & 43.79 & 10.04 & 4.90 & 2.29 & 5.22 & 5.88 & 11.91 & 0.48 & \textbf{0.17} \\
    & 10 & 98.86 & 47.99 & 39.98 & 12.70 & 5.58 & 5.07 & 5.79 & 8.81 & 14.86 & 0.46 & \textbf{0.21} \\
150 & 5 & 96.05 & 50.64 & 47.81 & 10.46 & 13.11 & 3.18 & 6.72 & 7.22 & 19.78 & 0.69 & \textbf{0.08} \\
    & 10 & 98.04 & 50.93 & 44.10 & 11.37 & 15.39 & 6.27 & 9.52 & 8.45 & 27.26 & 0.44 & \textbf{0.12} \\
200 & 5 & 92.30 & 46.75 & 49.21 & 10.53 & 24.17 & 3.73 & 9.07 & 7.57 & 25.26 & 0.61 & \textbf{0.06} \\
    & 10 & 92.88 & 48.25 & 41.70 & 10.11 & 38.92 & 6.64 & 9.63 & 8.39 & 32.85 & 0.50 & \textbf{0.14} \\
300 & 5 & 45.35 & 24.27 & 21.23 & 5.32 & 95.01 & 2.39 & 5.21 & 4.68 & 14.62 & 0.39 & \textbf{0.00} \\
    & 10 & 49.63 & 25.34 & 19.65 & 5.79 & 97.71 & 4.53 & 5.77 & 5.24 & 20.84 & 0.29 & \textbf{0.04} \\
\midrule
\textbf{Average} & & 83.82 & 43.35 & 38.44 & 9.54 & 36.85 & 4.26 & 7.11 & 7.03 & 20.92 & 0.48 & \textbf{0.10} \\
\bottomrule
\end{tabular}}
\end{table}

\begin{table}[htbp]
\centering
\caption{Average RDI values obtained under different due date settings.}
\label{tab:rdi_tf_rdd}
\resizebox{\textwidth}{!}{%
\begin{tabular}{ccccccccccccc}
\toprule
$\mathit{TF}$ & $\mathit{RDD}$ & EDD & FP & NEH & OMDD & MILP & CP & JPO20 & SR2 & DE & BRKGA & HDDE \\
\midrule
0.35 & 0.35 & 82.92 & 33.29 & 36.28 & 11.32 & 27.37 & 4.60 & 5.79 & 6.18 & 18.73 & 0.39 & \textbf{0.18} \\
     & 0.65 & 72.59 & 54.38 & 63.78 & 6.99 & 40.33 & 2.60 & 5.98 & 4.18 & 23.23 & 0.65 & \textbf{0.18} \\
0.65 & 0.35 & 90.79 & 33.60 & 26.90 & 11.65 & 35.17 & 5.45 & 8.81 & 10.11 & 21.81 & 0.35 & \textbf{0.03} \\
     & 0.65 & 88.98 & 52.13 & 26.78 & 8.21 & 44.52 & 4.40 & 7.88 & 7.65 & 19.91 & 0.55 & \textbf{0.02} \\
\midrule
\textbf{Average} & & 83.82 & 43.35 & 38.44 & 9.54 & 36.85 & 4.26 & 7.11 & 7.03 & 20.92 & 0.48 & \textbf{0.10} \\
\bottomrule
\end{tabular}%
}
\end{table}

The proposed \emph{HDDE} achieves the best overall performance, with an average RDI of $0.10$ in Table~\ref{tab:rdi_avg} and the lowest value in every one of the eight instance groups and in all four due-date combinations of Table~\ref{tab:rdi_tf_rdd}. Its advantage widens with instance size: the average RDI falls from $0.17$ at $n = 100$, $m = 5$ to $0.00$ at $n = 300$, $m = 5$, indicating that the tardiness-guided destroy-and-repair local search becomes more, not less, effective as the search space grows --- precisely the regime in which exact methods are least usable.

Among the literature methods, BRKGA performs best, with an average RDI of $0.48$ --- a strong benchmark, yet one the proposed approach surpasses in every instance group. The exact CP method (RDI $= 4.26$) clearly dominates MILP (RDI $= 36.85$), whose deviation grows sharply with instance size and reaches $97.71$ at $n = 300$, $m = 10$, while the dispatching heuristics OMDD, JPO20, and SR2 show consistently larger deviations, reflecting their limited adaptability across both instance scale and due-date conditions.

The contrast between the original DE (RDI $= 20.92$) and \emph{HDDE} (RDI $= 0.10$) is particularly notable: a reduction of more than 99\% in average deviation, observed consistently across both tables. This gap underscores that the gains reported here stem not from the DE paradigm itself, but from the problem-specific operators and local search mechanisms layered on top of it.

Overall, tables~\ref{tab:rdi_avg} and~\ref{tab:rdi_tf_rdd} confirm that the proposed algorithm consistently outperforms the benchmark methods across instance sizes, machine configurations, and due-date settings, and does so while consuming only a fraction of the computational budget
granted to those methods (Section~\ref{subsubsec:termination}).

\subsection{Graphical Analysis of Results}

\begin{figure}[htbp]
    \centering
    \includegraphics[width=0.95\textwidth]{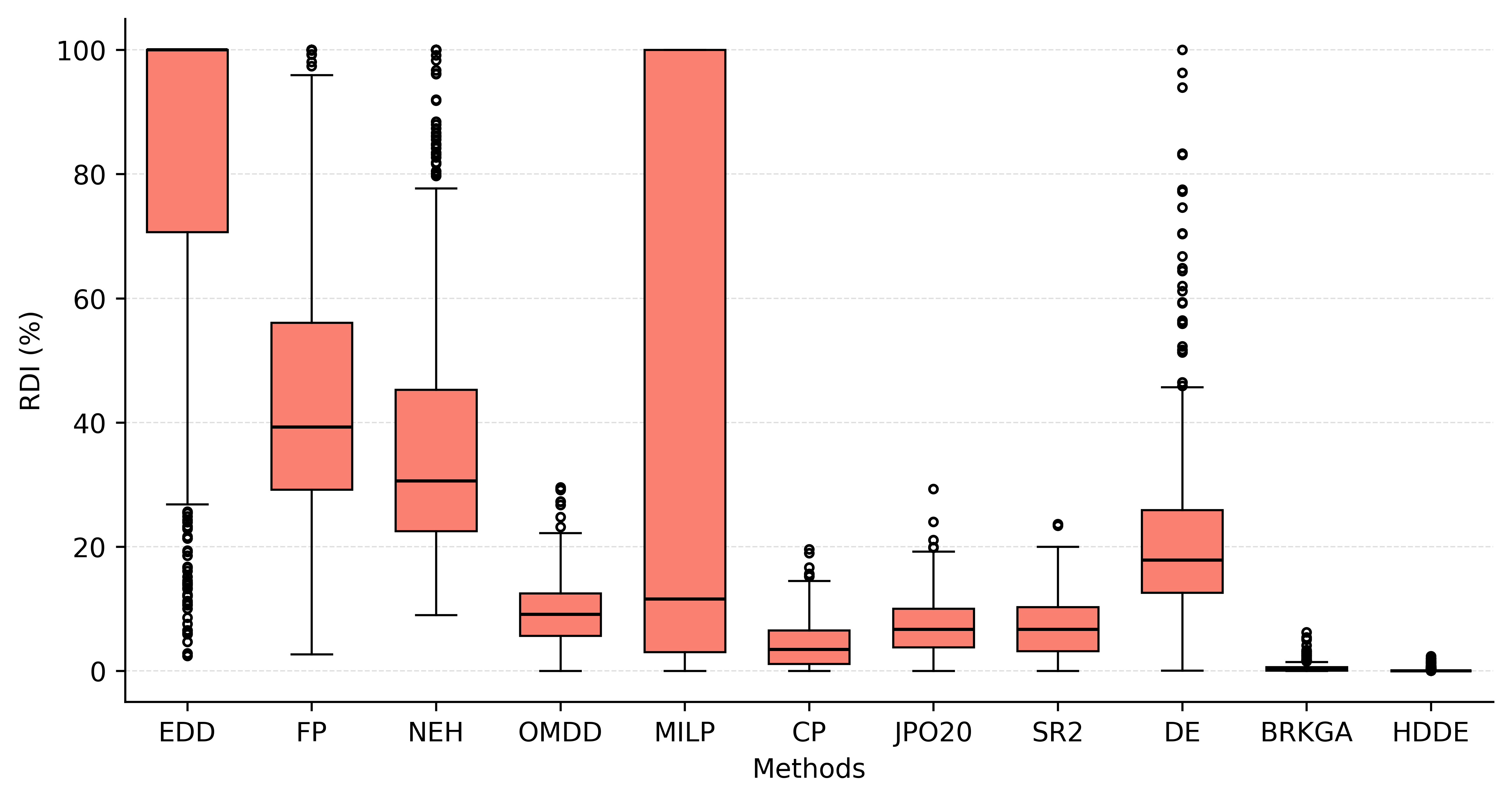}
    \caption{Distribution of RDI values obtained by the compared approaches.}
    \label{fig:overall_rdi}
\end{figure}

\Cref{fig:overall_rdi} summarizes the overall RDI distributions across the complete benchmark set. The proposed \emph{HDDE} exhibits the lowest median RDI and the smallest dispersion among all methods, confirming its ability to consistently generate high-quality solutions, and substantially improves upon the original DE algorithm. These observations are consistent with the numerical results reported in tables~\ref{tab:rdi_avg} and~\ref{tab:rdi_tf_rdd}.

\begin{figure}[htbp]
\centering
\includegraphics[width=\textwidth]{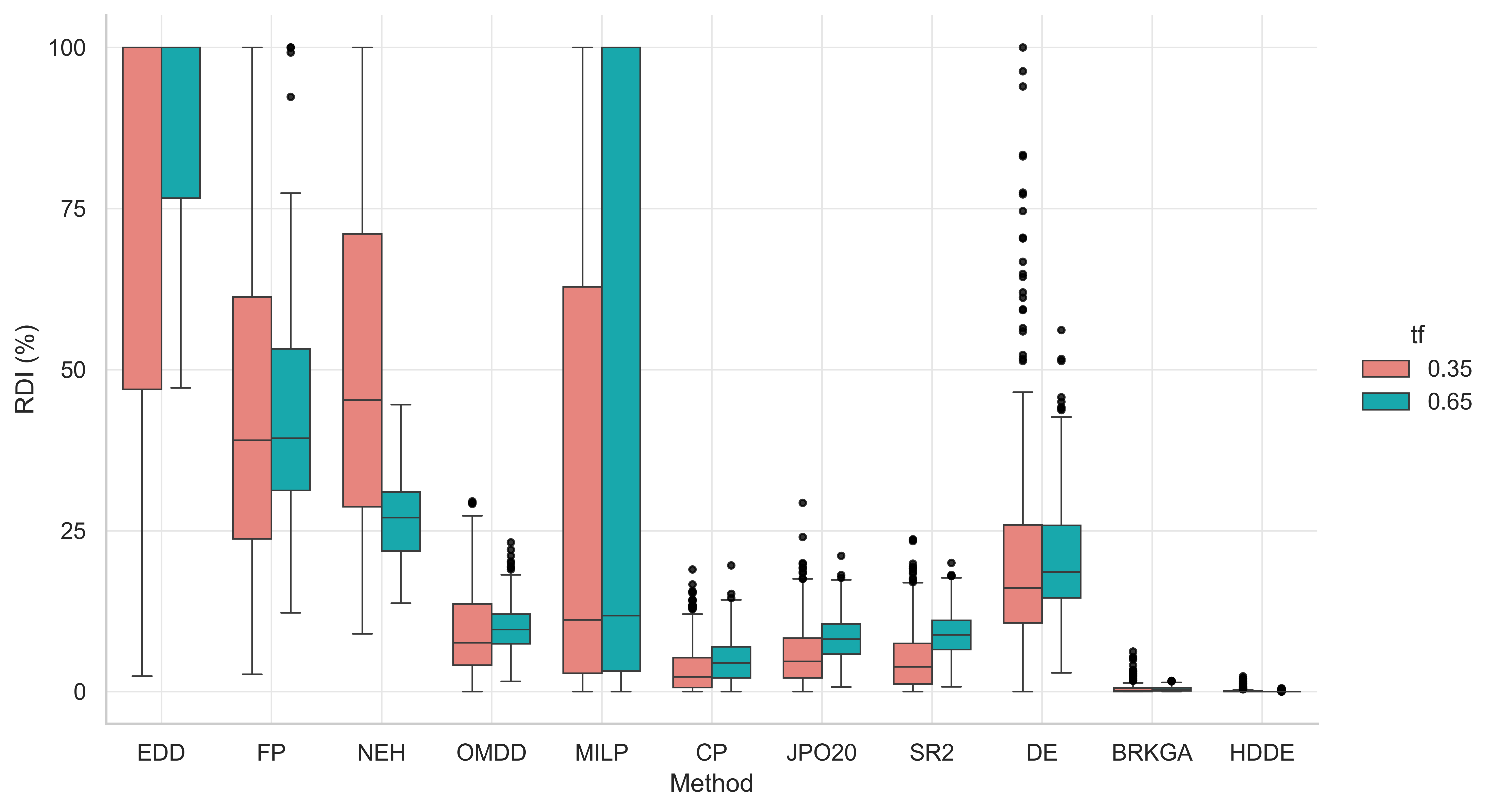}
\caption{Distribution of RDI values for different tardiness factor (TF) values.}
\label{fig:tf}
\end{figure}

Figure~\ref{fig:tf} illustrates the influence of the tardiness factor on solution quality. The proposed \emph{HDDE} consistently achieves the lowest median RDI values under both $\mathit{TF}$ settings, demonstrating robustness to different due-date tightness conditions, whereas the benchmark methods are more strongly affected by changes in the tardiness factor.

\emph{HDDE} maintains interquartile ranges that remain compressed near zero across both $\mathit{TF}$ levels, in contrast to methods such as EDD and MILP, whose boxes span the greater part of the RDI range regardless of due-date tightness. The DE algorithm exhibits a different pattern: its interquartile range is comparatively narrow, but it produces a long tail of outliers extending to the maximum RDI value, indicating occasional failures on individual instances rather than uniformly poor performance. BRKGA, the strongest benchmark method, shows a low median RDI similar to that of \emph{HDDE}, but with a noticeably wider spread of outliers, particularly under the looser $\mathit{TF} = 0.35$ setting. This suggests that while BRKGA can match the proposed method on individual instances, it is less consistent across the full benchmark set, which reinforces the success rate advantage reported for \emph{HDDE} in Table~\ref{tab:sr_results}.

\begin{figure}[H]
\centering
\includegraphics[width=\textwidth]{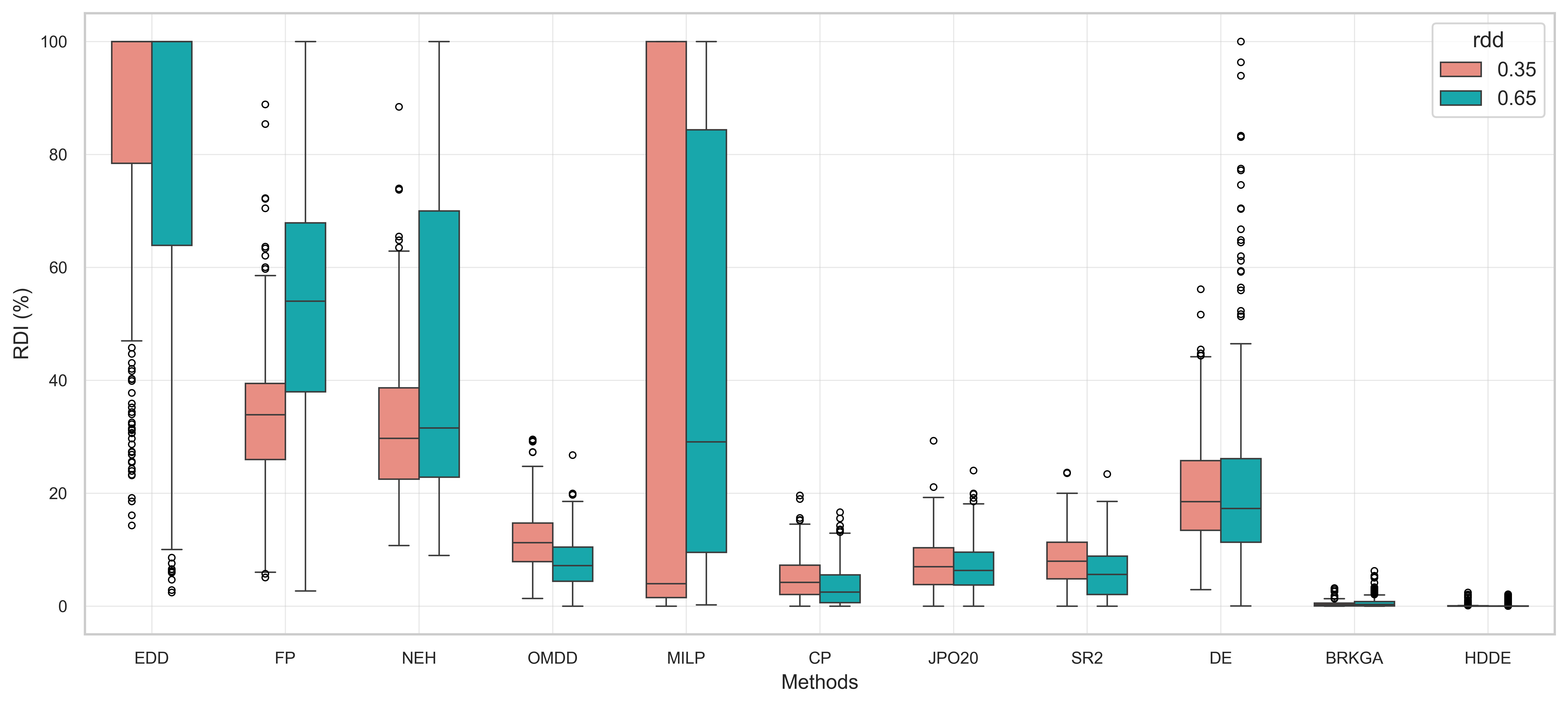}
\caption{Distribution of RDI values for different relative due date range (RDD) values.}
\label{fig:rdd}
\end{figure}

\Cref{fig:rdd} shows the impact of the relative due date range on algorithm performance. The proposed \emph{HDDE} remains highly consistent across both settings, achieving near-zero median RDI values with very small dispersion, and BRKGA is the only competing method to display comparably stable behaviour. The constructive heuristics and the exact models are considerably more sensitive to due-date dispersion, with several of them deteriorating markedly as the due dates become more widely spread. The remaining methods are less affected, but all of them remain clearly inferior to \emph{HDDE} under both settings.

\begin{figure}[htbp]
\centering
\includegraphics[width=\textwidth]{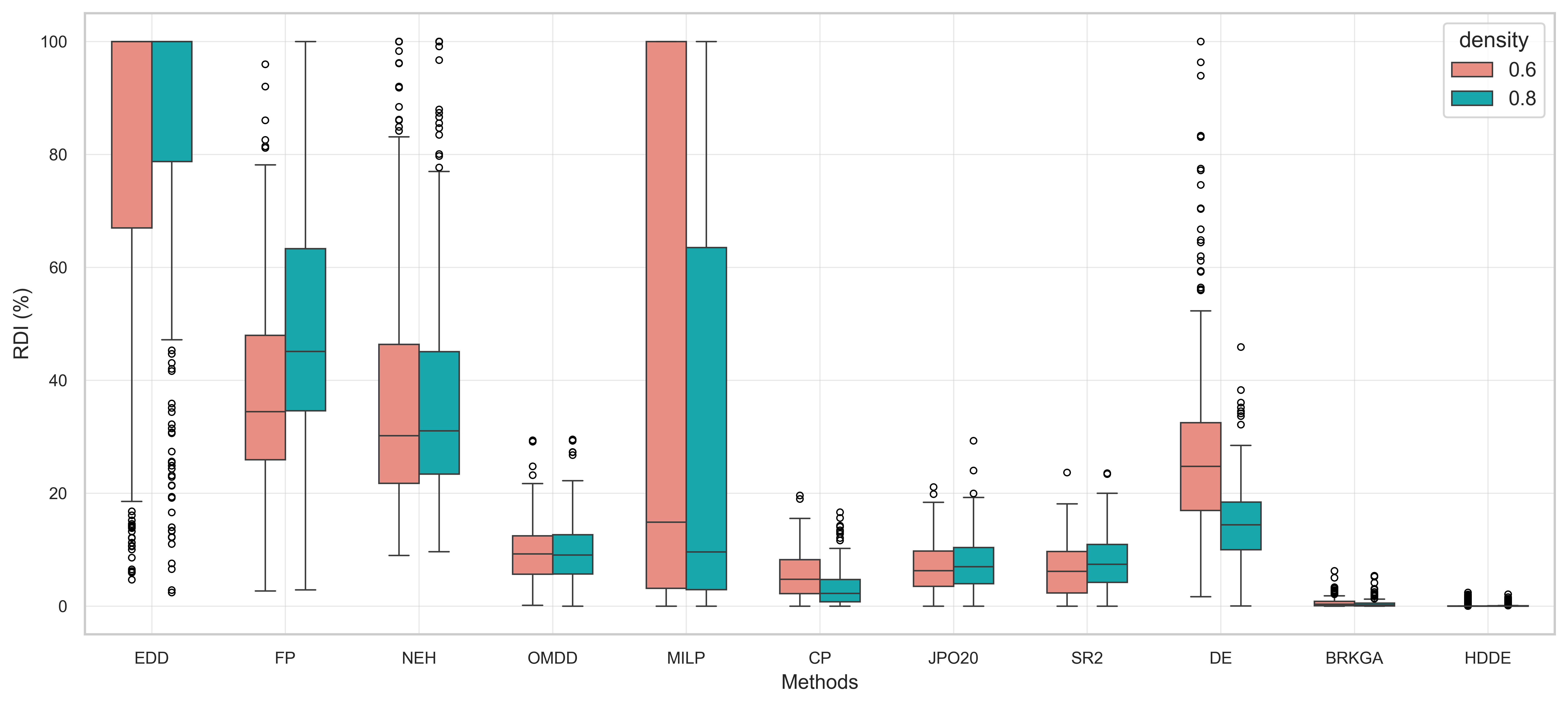}
\caption{Distribution of RDI values under different missing-operation densities.}
\label{fig:density}
\end{figure}

\Cref{fig:density} presents the distribution of RDI values for different missing-operation densities. Overall, missing-operation density has a method-specific effect on performance, with no uniform trend across the benchmark algorithms. \emph{HDDE} is essentially insensitive to this factor, consistently achieving the lowest and most stable RDI values, and BRKGA is its closest competitor. These results confirm that the effectiveness of \emph{HDDE} is robust to variations in problem structure.

\begin{figure}[htbp]
\centering
\includegraphics[width=\textwidth]{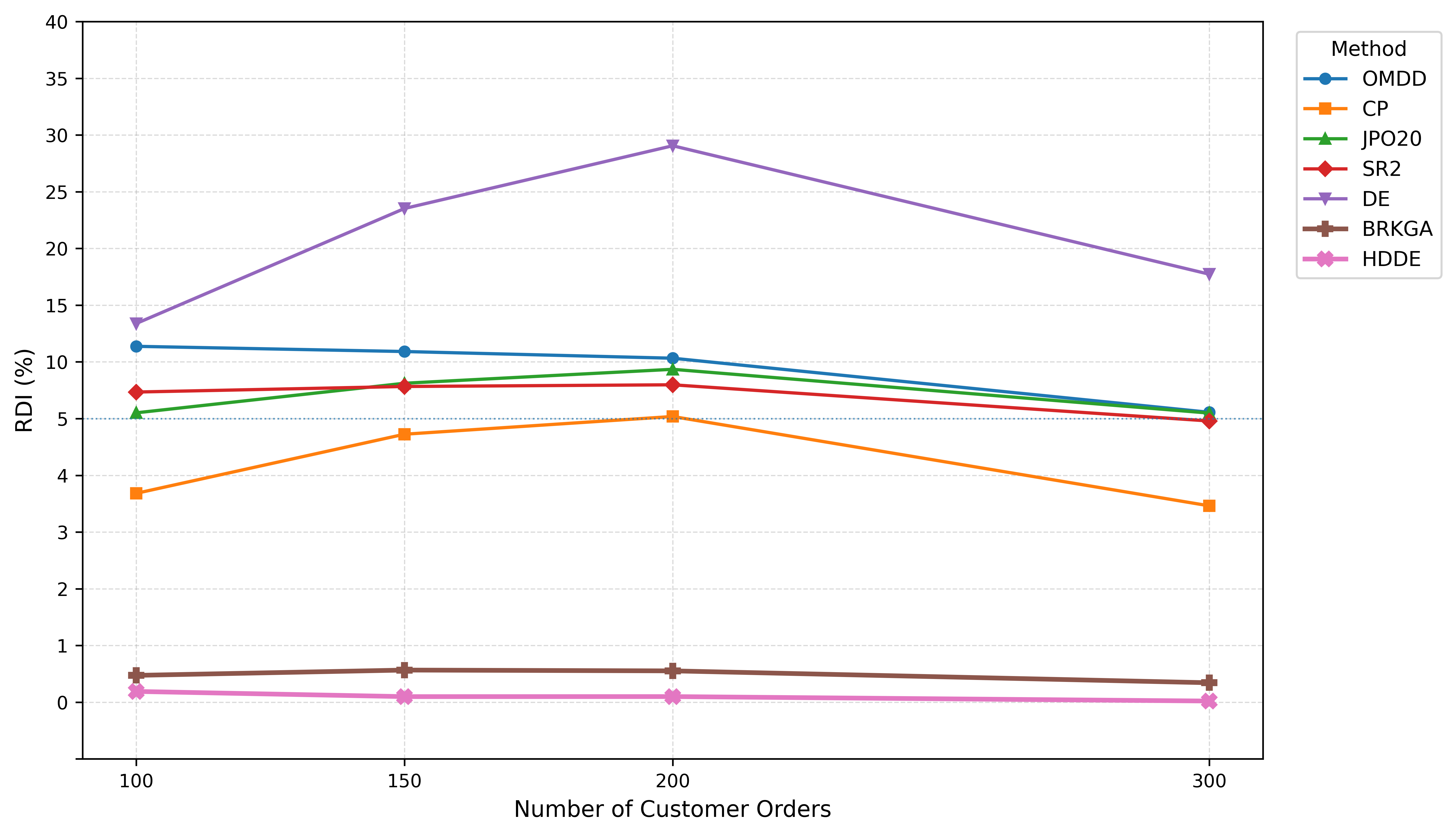}
\caption{Average RDI values with respect to the number of customer orders.}
\label{fig:rdi_orders}
\end{figure}

\Cref{fig:rdi_orders} illustrates the variation of average RDI values with respect to the number of customer orders. The proposed \emph{HDDE} achieves the lowest RDI for all problem sizes, with values below 0.2\% that further decrease to nearly zero for the largest instances, demonstrating excellent scalability. BRKGA is the strongest benchmark approach, maintaining RDI values between approximately 0.3\% and 0.6\%, yet it remains consistently inferior to \emph{HDDE}.

Among the remaining methods, CP consistently outperforms OMDD, JPO20 and SR2, with RDI values between about 3.5\% and 5\%. OMDD improves steadily as the number of orders increases, whereas JPO20 and SR2 deteriorate or remain stable up to 200 orders and improve only for the largest instances; nevertheless, all three remain considerably worse than \emph{HDDE} and BRKGA. DE exhibits the poorest and most size-sensitive performance, with its RDI peaking at about 29\% for 200 orders.

The proposed \emph{HDDE} consistently achieves the lowest RDI values across all problem sizes, demonstrating strong robustness and scalability, and substantially outperforms the original DE algorithm. Overall, the figure confirms the effectiveness of the proposed approach, particularly for larger problem instances where the search space becomes increasingly complex --- precisely the regime in which exact methods are least usable.

Table~\ref{tab:sr_results} reports the success rate of each method, defined as the percentage of instances on which the method obtains the best-known solution (ties are credited to all methods attaining the best value). \emph{HDDE} achieves the highest success rate, obtaining the best solution on $71.72\%$ of the instances. BRKGA ranks second with $21.88\%$, less than one-third of the success rate of \emph{HDDE}, followed by CP ($7.34\%$), SR2 ($2.81\%$) and MILP ($2.19\%$). EDD, FP, NEH and the standard DE fail to obtain the best solution on any instance. Since multiple methods may obtain the same best result on an instance, the SR values do not necessarily sum to 100\%.

\begin{table}[htbp]
\centering
\caption{Success Rate (SR) of the compared methods.}
\label{tab:sr_results}
\resizebox{\textwidth}{!}{%
\begin{tabular}{lccccccccccc}
\toprule
Method & EDD & FP & NEH & OMDD & MILP & CP & JPO20 & SR2 & DE & BRKGA & HDDE \\
\midrule
SR (\%) & 0.00 & 0.00 & 0.00 & 0.16 & 2.19 & 7.34 & 0.47 & 2.81 & 0.00 & 21.88 & \textbf{71.72} \\
\bottomrule
\end{tabular}%
}
\end{table}

Table~\ref{tab:exec_time} reports the mean execution time of \emph{HDDE} relative to the time budget allotted to all compared methods. Since the generation limit is reached before the time limit on every instance (Section~\ref{subsubsec:termination}), \emph{HDDE} consumes on average only $10.7\%$ of its allotted budget. This proportion remains within a narrow range across the benchmark, from $8.4\%$ for $n = 100$, $m = 10$ to $13.5\%$ for $n = 300$, $m = 5$. Consequently, the comparisons reported in Tables~\ref{tab:rdi_avg} and~\ref{tab:sr_results} are conservative: \emph{HDDE} attains the lowest average RDI in every instance group and the highest success rate while using approximately one-ninth of the computational time available to the competing methods.

\begin{table}[htbp]
\centering
\caption{Mean execution time of \emph{HDDE} against the time budget of $(m \times n) / 2$ seconds granted to every compared method.}
\label{tab:exec_time}
\resizebox{\textwidth}{!}{%
\begin{tabular}{ccrrr}
\toprule
$n$ & $m$ & Mean time (s) & Budget $(m\times n)/2$ (s) & Budget used (\%) \\
\midrule
100 & 5 & 31.68 & 250.0 & 12.7 \\
    & 10 & 42.22 & 500.0 & 8.4 \\
150 & 5 & 47.72 & 375.0 & 12.7 \\
    & 10 & 67.51 & 750.0 & 9.0 \\
200 & 5 & 65.00 & 500.0 & 13.0 \\
    & 10 & 92.98 & 1000.0 & 9.3 \\
300 & 5 & 101.25 & 750.0 & 13.5 \\
    & 10 & 151.36 & 1500.0 & 10.1 \\
\midrule
\multicolumn{2}{c}{\textbf{Average}} & \textbf{74.97} & \textbf{703.1} & \textbf{10.7} \\
\bottomrule
\end{tabular}%
}
\end{table}

These results are consistent with the average RDI analysis. Since a low average deviation does not necessarily translate into frequently obtaining the best solution, it is noteworthy that \emph{HDDE} excels on both criteria, achieving the lowest average RDI as well as the highest success rate.

Furthermore, the contrast between the standard DE, which never obtains the best solution, and \emph{HDDE}, which does so on $71.72\%$ of the instances, suggests that the performance gains stem primarily from the problem-specific operators and the local search procedure rather than from the DE framework itself.

Table~\ref{tab:wilcoxon} reports the results of the Wilcoxon signed-rank test comparing \emph{HDDE} with BRKGA, the strongest benchmark method. The test is applied to paired per-instance objective values, which is appropriate since all methods are evaluated on the same set of instances. Across the complete benchmark, the two methods yield different objective values on $626$ of the $640$ instances, and the rank sum favouring \emph{HDDE} exceeds that favouring BRKGA by a factor of approximately six ($168\,624$ versus $27\,628$). The resulting statistic, $|Z| = 15.573$, far exceeds the critical value of $2.580$; hence, the null hypothesis of equal performance is rejected at $\alpha = 0.01$.

\begin{table}[htbp]
\caption{Wilcoxon signed-rank test comparing HDDE with BRKGA on total tardiness. $Rank^{+}$ aggregates the ranks of instances on which HDDE attains the lower objective value and $Rank^{-}$ those on which BRKGA does; NWT is the number of instances on which the two methods differ. $Z_{Cri} = 2.580$ corresponds to a two-tailed test at $\alpha = 0.01$.}
\label{tab:wilcoxon}
\centering
\scriptsize
\resizebox{\textwidth}{!}{
\begin{tabular}{l l c c c c c c}
\hline
\textbf{Comparison} & \textbf{Group} & \textbf{NWT/Total} & $\mathbf{Rank^+}$ & $\mathbf{Rank^-}$ & $\mathbf{|Z|}$ & $\mathbf{Z_{Cri}}$ & \textbf{Significant} \\
\hline
HDDE vs BRKGA & $n = 100$ & 150/160 & 9216 & 2110 & 6.666 & 2.580 & Yes \\
 & $n = 150$ & 157/160 & 10800 & 1603 & 8.059 & 2.580 & Yes \\
 & $n = 200$ & 159/160 & 10884 & 1836 & 7.780 & 2.580 & Yes \\
 & $n = 300$ & 160/160 & 11646 & 1234 & 8.870 & 2.580 & Yes \\
\hline
\textbf{Overall} & \textbf{All} & \textbf{626/640} & \textbf{168624} & \textbf{27628} & \textbf{15.573} & \textbf{2.580} & \textbf{Yes} \\
\hline
\end{tabular}
}
\end{table}

The difference is also statistically significant within every instance-size group, with $|Z|$ ranging from $6.666$ for $n = 100$ to $8.870$ for $n = 300$. The advantage of \emph{HDDE} is most pronounced for the largest instances: for $n = 300$, the two methods differ on all $160$ instances, and the rank sum favouring BRKGA accounts for less than $10\%$ of the total. These findings are consistent with the average RDI results and confirm that the superiority of \emph{HDDE} is maintained, and even strengthened, as the problem size increases.

\section{Conclusions}
\label{sec:conclusion}

This study proposed a hybrid discrete differential evolution algorithm, denoted \emph{HDDE}, for the customer order scheduling problem with missing operations. The method integrates an evolutionary search, based on a positional perturbation operator and an order-based crossover whose inheritance ratio adapts to the fitness gap between the parents, with a destroy-and-repair local search. The removal rule of that local search constitutes the principal contribution: orders are selected by a weight that combines the tardiness of an order with its position in the sequence, so that an order finishing on time, but delaying the orders placed after it, also becomes a candidate for relocation. All parameters were calibrated automatically by iterated racing.

Computational experiments were carried out on the 640 benchmark instances of de~Abreu et~al.~\cite{DEABREU2022101149} and compared against the ten methods previously evaluated on that benchmark. \emph{HDDE} attained the lowest average relative deviation index in every instance group, with an overall value of $0.10$ against $0.48$ for the best existing method, and returned the best known solution for $71.72\%$ of the instances against $21.88\%$. A Wilcoxon signed-rank test confirmed that the improvement over BRKGA is statistically significant at the $1\%$ level. These results were obtained while consuming, on average, approximately one tenth of the computation time allowed to the competing methods, and the margin of improvement was found to widen with instance size, which is the regime in which exact methods are least applicable.

Several directions appear worth pursuing. The removal rule developed here exploits a structural property that is not specific to this variant, namely that an order may contribute to the tardiness of others without being tardy itself, and its transfer to related environments such as flexible job shops or hybrid flow shops with missing operations merits investigation. A second direction concerns the extension of the framework to multi-objective formulations, in which total tardiness is optimised jointly with measures such as makespan or total completion time. Finally, the present study assumes that all orders are available at time zero; the treatment of dynamic arrivals, in which orders are released over time and the schedule must be revised accordingly, would bring the model closer to the conditions observed in the industrial setting that motivates it.

\section*{CRediT authorship contribution statement}

\textbf{Gaurav Srivastava:} Conceptualization, Methodology, Software, Validation, Formal analysis, Investigation, Data curation, Visualization, Writing -- review \& editing, Supervision.

\textbf{Tanmesh Singh:} Software, Investigation, Data curation, Visualization, Writing -- original draft.

\textbf{Krishna Pratap Singh:} Conceptualization, Validation, Formal analysis, Writing -- review \& editing.

\textbf{Sachchida Nand Chaurasia:} Conceptualization, Validation, Formal analysis, Writing -- review \& editing.

\textbf{Rammohan Mallipeddi:} Conceptualization, Validation, Formal analysis,
Writing -- review \& editing, Supervision, Project administration.

\section*{Declaration of Competing Interest}

The authors declare that they have no known competing financial interests or personal relationships that could have appeared to influence the work reported in this paper.

\section*{Data Availability}

The benchmark instances, source code, and supplementary materials used in this study are available from the corresponding author upon request.

\section*{Acknowledgements}

This research was supported by Basic Science Research Program through the National Research Foundation of Korea (NRF) funded by the Ministry of Education (RS-2026-25480755).

\bibliographystyle{elsarticle-num}
\bibliography{references}

\end{document}